\documentclass[letterpaper]{article} 
\usepackage{aaai2027}  
\usepackage[hyphens]{url}  
\usepackage{graphicx} 
\usepackage{natbib}  
\usepackage{caption} 
\usepackage{algorithm}
\usepackage{algorithmic}
\usepackage{amssymb} 
\usepackage{tcolorbox}
\usepackage{newfloat}
\usepackage{listings}
\usepackage{multirow}
\usepackage{amsmath}
\DeclareCaptionStyle{ruled}{labelfont=normalfont,labelsep=colon,strut=off} 
\floatstyle{ruled}
\newfloat{listing}{tb}{lst}{}
\floatname{listing}{Listing}

\usepackage{booktabs}
\usepackage{subcaption}
\usepackage{comment}

\title{VTETree: Mitigating Tool Unawareness of VLM-Based Agents via Visual-Centric Tool-Evidence Tree}
\author{
    Yuran Xiang\textsuperscript{\rm 1}\thanks{Email: \texttt{xiangyuranyp@stu.pku.edu.cn}}, Zifan Wang\textsuperscript{\rm 1}, Yunong Wu\textsuperscript{\rm 1}, Yutong Wu\textsuperscript{\rm 1}, Zhi-Hong Deng\textsuperscript{\rm 1}\thanks{Email: \texttt{zhdeng@pku.edu.cn}}\corresponding,
}
\affiliations{
    \textsuperscript{\rm 1} State Key Laboratory of General Artificial Intelligence, \\ School of Intelligence Science and Technology, Peking University
}

\begin{document}

\maketitle

\begin{abstract}
Frozen Vision-Language Models (VLMs) often behave unreliably when acting as agents with visual tools due to dual-level tool unawareness: (1) tool-preference unawareness, where the agent blindly applies fixed label sets, and (2) tool-cooperation unawareness, where it fails to compose effective multi-tool strategies. These two failure modes stem from the sequential nature of serial tool-calling agents, motivating us to organize tool-generated visual evidence as a tree structure to improve tool-calling reliability. We therefore introduce VTETree, a training-free, zero-shot framework that builds the Visual-Centric Tool-Evidence Tree to organize tool-generated visual evidence and enable evidence-grounded branching. It is further supported by the macro-level Tree Planner and the micro-level Parallel Executor to enable tool-level operational exploration. Across a range of visual perception and reasoning benchmarks, VTETree consistently outperforms serial visual agents and remains effective even with 7B-scale VLMs, confirming its architectural robustness. 
\end{abstract}


\section{Introduction}
\label{sec:intro}

Vision-Language Models (VLMs), such as GPT-4o and Gemini \cite{hurst2024gpt,comanici2025gemini}, as well as open-source counterparts like LLaVA and Qwen-VL \cite{liu2023visual,bai2025qwen25vltechnicalreport}, have significantly advanced multimodal understanding by integrating visual and textual information with both world knowledge and reasoning capabilities. Building on this progress, recent work further extends VLMs into visual tool-augmented agentic systems \cite{yang2023mm,suris2023vipergpt,gupta2023visual} capable of planning, invoking external visual tools, reflecting on tool outputs, and generating executable code for complex tasks.

\begin{figure*}[tb]
  \centering
  \includegraphics[width=\textwidth]{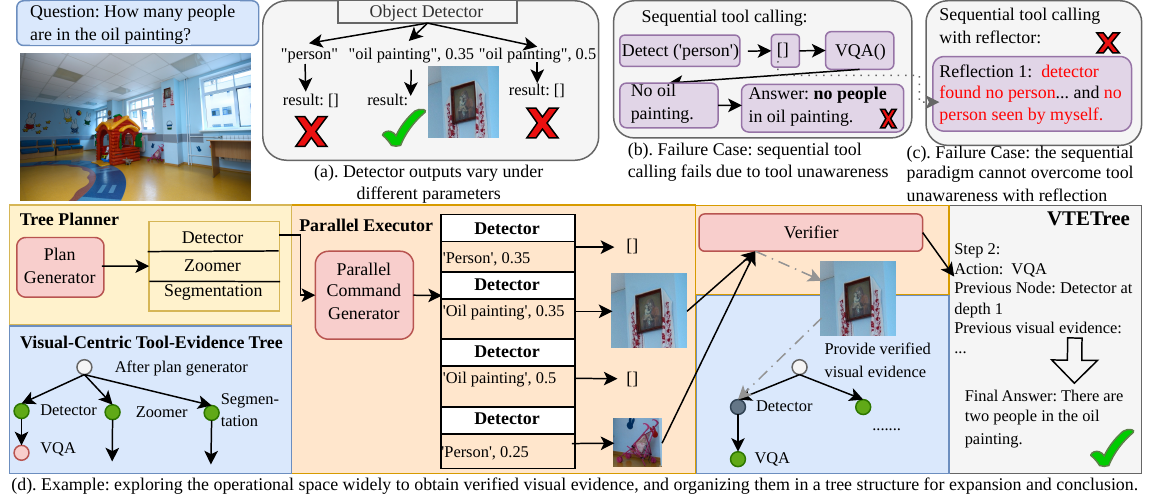}
  \caption{Calling visual tools with a frozen VLM is challenging due to tool unawareness: models often favor incorrect labels (a) or suboptimal tool cooperation (b), and even reflection modules cannot reliably recover from such failures (c). We therefore introduce VTETree to mitigate this unawareness with visual evidence structurally (d).} 
  \label{fig:fig1}
\end{figure*}

This agentic paradigm builds on pure-language LLM agents~\cite{yao2022react,yang2023auto}, but faces a dual-level tool-unawareness challenge when applied to VLMs. At the micro level, unlike LLM agents with deterministic tools (e.g., calculators), VLM agents rely on deep-learning-based perceptual tools whose outputs are uncertain and parameter-sensitive. As shown in Fig.~\ref{fig:fig1}(a), a detector may fail with one label but succeed under another configuration, while a frozen VLM cannot anticipate such tool-specific preferences, a failure we term tool-preference unawareness. At the macro level, this uncertainty further causes tool-cooperation unawareness. In a serial planning space, the agent may over-trust incomplete or erroneous tool outputs and continue downstream reasoning on unreliable evidence, as illustrated in Fig.~\ref{fig:fig1}(b). Therefore, micro-level perceptual uncertainty can accumulate into macro-level cooperation failures, revealing a structural limitation of serial visual  agents that persists even as VLMs improve.

Existing inference-time agents mitigate tool unawareness mainly through prompting, visual-output analysis, planner-verifier designs, or reflection modules~\cite{yang2023mm,hu2024visual,zhao2025pyvision,lu2025octotools,zhang2025agentic}. However, these methods still organize tool use as a serial evidence chain. Once an early tool output is empty or erroneous, the agent is easily anchored to a narrow visual hypothesis and lacks a mechanism to introduce alternative evidence, as illustrated in Fig.~\ref{fig:fig1}(c). Training-based approaches can improve tool awareness through supervised or reinforcement learning~\cite{ke2025dwim,huang2025visualtoolagent}, but they require task- or tool-specific data and depart from the training-free setting. This leaves an inference-time gap: visual agents need a structure that can maintain multiple visual hypotheses rather than collapse onto a single tool output. We therefore posit that organizing tool-generated visual evidence as a tree can mitigate tool unawareness by enabling evidence-grounded branching.

Motivated by this insight, we propose \textbf{VTETree}, a training-free framework that improves the inference-time reliability of VLM agents through the \textbf{V}isual-Centric \textbf{T}ool-\textbf{E}vidence \textbf{Tree}. Instead of organizing tool use as a single serial trajectory, VTETree treats verified visual tool outputs as the agent state and maintains them in a tree that also serves as a scheduling structure, as illustrated in Fig.~\ref{fig:fig1}(d). Unlike tree methods that branch over textual thoughts or select a single trajectory via scalar rewards~\cite{yao2023tree,zhou2023language,wang2025visuothink}, VTETree branches over visual evidence and preserves multiple evidence paths for final synthesis. Each tool node expands only when its execution yields verifier-accepted image evidence. Otherwise, it is marked as non-expandable to prevent belief drift. This expansion allows the agent to preserve multiple tool-calling hypotheses while reducing over-trust in erroneous tool outputs.

Built on this Visual-Centric Tool-Evidence Tree, VTETree introduces two modules for inference-time tool exploration. At the macro level, the \textbf{Tree Planner} explores different tool-composition paths over the evidence tree, reducing over-commitment to a single tool trajectory. At the micro level, the \textbf{Parallel Executor} samples multiple tool-calling variants in parallel, compares their outputs, and retains visual evidence through verification.  This parallel contrast makes tool capability boundaries observable within a single inference process by exposing which configurations produce reliable evidence and which indicate tool failure. Together, these designs allow VTETree to actively explore tool configurations and tool-cooperation paths without fine-tuning.

We evaluate VTETree on several visual perception and reasoning benchmarks using open-source and closed-source VLMs. VTETree consistently outperforms prior training-free serial agents and substantially reduces perception-induced failures rooted in tool unawareness. By offloading strategic complexity from prompts to an explicit tree structure, it lowers the reasoning burden and remains stable even at the 7B scale where previous designs collapse, showing that our robustness originates from architectural design rather than model size. In summary, our main contributions are:

\begin{itemize}
\item We present VTETree, a novel training-free framework that mitigates visual tool unawareness in agents by performing tool exploration in the operational parameter space and tree-structured tool cooperation.

\item We design the Visual-Centric Tool-Evidence Tree as the key component of VTETree for robust visually grounded agentic reasoning, together with the Tree Planner and the Parallel Executor for the agentic cycle.

\item We conduct comprehensive experiments across multiple visual perception and reasoning benchmarks, showing that VTETree achieves consistent gains across several VLMs, reflecting robustness rooted in structural design.

\end{itemize}

\section{Related Work}
\label{sec:related}

\noindent\textbf{LLM Agents.}
LLM agents combine iterative reasoning and external tool use. Planning approaches \cite{wang2023plan,yao2022react, kojima2022large,wei2022chain,wang2022self} support task decomposition and iterative reasoning, while Toolformer-style methods explore tool selection and invocation \cite{schick2023toolformer,yang2023gpt4tools,wu2024avatar}. However, these language agents typically assume deterministic tools, unlike VLM agents operating with noisy visual tools and uncertain tool behaviors.

\begin{figure*}[tb]
  \centering
  \includegraphics[width=0.92\textwidth]{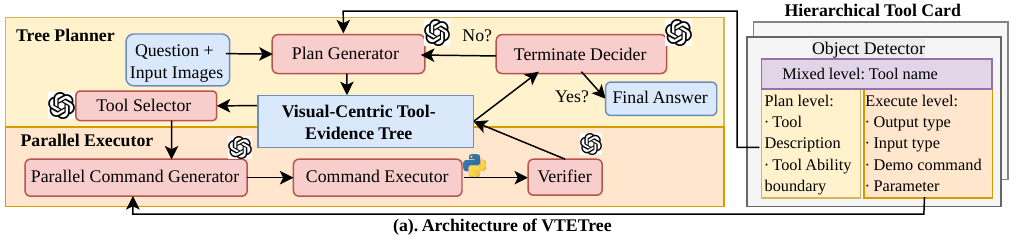}
  \includegraphics[width=0.92\textwidth]{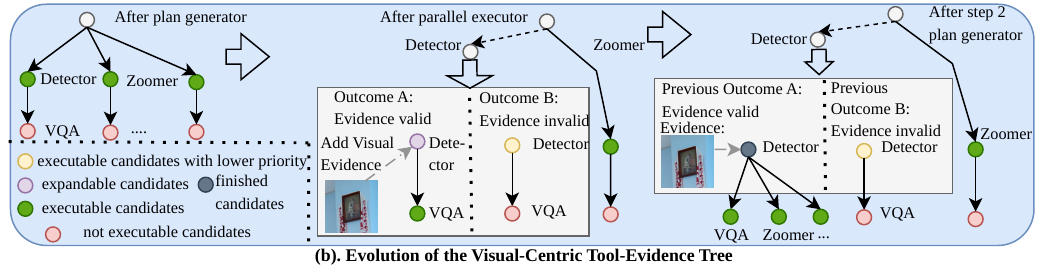}
  \caption{Overview of the VTETree framework. (a) High-level architecture of VTETree combining the Visual-Centric Tool-Evidence Tree, the Tree Planner, and the Parallel Executor. (b) Evolution of the tree. Candidate actions and verified visual evidence are integrated into the tree, enabling evidence-driven tool cooperation through node-level management.} 
  \label{fig:main}
\end{figure*}

\noindent\textbf{Multimodal Tool Use.} Visual agents generate code or invoke fixed toolsets, typically through serial execution~\cite{gupta2023visual,suris2023vipergpt, hu2024visual,liu2025thinking,shen2023hugginggpt}. Other methods use cropping or Python-based operations~\cite{gao2025interleaved,marsili2025visual,zhao2025pyvision}, introduce planners and verifiers in sequential pipelines~\cite{lu2025octotools,deng2025toolscope}, or select one candidate instruction per iteration along a single history~\cite{ke2024hydra}. Recent approaches improve tool awareness through fine-tuning~\cite{ke2025dwim,liu2024llava,wang2025pixel,zhang2025adaptive,su2025openthinkimg}. In contrast, our work focuses on training-free architectural enhancements for VLM agents.

\noindent\textbf{Tree-Structured Reasoning.}
Tree-based methods extend serial reasoning by branching over textual thoughts~\cite{yao2023tree,wu2025astar,lin2025se} or searching over executed actions and observations to optimize a single trajectory via scalar feedback~\cite{zhou2023language,yang2026tooltree,qin2023toolllm,hu2023tree,wang2025visuothink}. Meanwhile, visual search methods follow predefined perception workflows over image regions~\cite{wang2025divide, wang2025retrieval}. VTETree instead targets agentic tool orchestration, combining cross-tool branching with within-tool parallel exploration while preserving multiple visual evidence paths for final synthesis.

\section{Methods}
\label{sec:method}

\subsection{Overview}

\begin{figure*}[tb]
  \centering
  \includegraphics[width=0.96\textwidth]{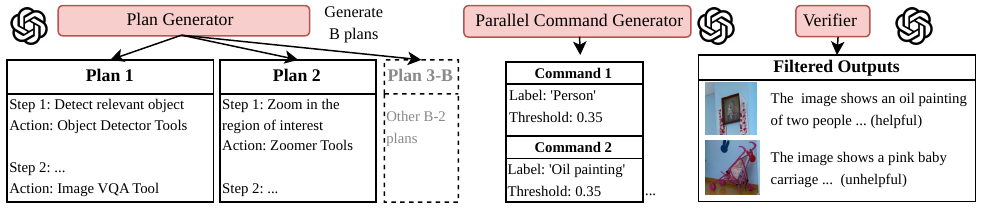}
  \caption{Key modules of the Plan Generator, Parallel Command Generator, and the Verifier in VTETree.} 
  \label{fig:component}
\end{figure*}

Given a question $\mathrm{Q}$ and an image set $\mathrm{I}$, VTETree iteratively plans and executes visual tools over a Visual-Centric Tool-Evidence Tree with verified visual tool outputs as the agent state, as shown in Fig.~\ref{fig:main}. At each step, the Tree Planner generates evidence-conditioned tool hypotheses for macro-level exploration, while the Parallel Executor expands the selected action into diverse operational configurations at the micro level, as shown in Fig.~\ref{fig:component}. Valid evidence is written back to the corresponding tree node to guide subsequent planning and complete the agentic loop. The complete inference procedure is summarized in Algorithm 1 of Appendix A.

\subsection{Visual-Centric Tool-Evidence Tree}
\label{3.2}

The Visual-Centric Tool-Evidence Tree is the persistent evidence and scheduling structure of VTETree. Unlike serial agents that update a single evidence chain, it serves as an explicit multimodal structure that organizes verified visual tool outputs as the agent state and supports evidence-grounded branching over multiple visual hypotheses. The root is initialized with the input image set $\mathrm{I}$, and each subsequent node corresponds to a proposed tool action and its resulting visual evidence. A node may expand only after its execution returns new and valid visual evidence, whereas nodes producing empty, invalid, or text-only outputs are non-expandable. The branching factor $B$ controls the maximum tree width.

\noindent\textbf{Tree Node Representation.} Each node in the tree encodes both a proposed tool action and its visual evidence obtained through  execution. Formally, a node $n$ is represented as:
\begin{align}
n = (P, T, G, S, C)
\end{align}
Here, $P$ identifies the parent node for backtracking, $T$ denotes the tool associated with the action, $G$ specifies the tool-level goal, $S$ stores the multimodal state containing verified visual outputs such as crops or masks, and $C$ records the set of child node indices for subsequent exploration. 

The Planner instantiates a node by assigning $(P,T,G)$, while $S$ is populated after tool execution and verification. Aligning the node structure with this plan-execute workflow ensures stable node states for subsequent reasoning.

\noindent\textbf{Node Instantiation and Expansion.} The Visual-Centric rule determines whether a node in the tree is eligible for expansion. When the Planner proposes an action, a corresponding node is instantiated with its parent $P$, tool $T$, and goal $G$, and is added as an executable candidate. After the associated tool is executed, the node becomes finalized and expandable only if the Verifier accepts its output as new and valid visual evidence, such as localized crops or segmentation masks, which is stored in $S$. If the execution returns no verified visual evidence or  text-only output from the VLM, the node is marked as non-expandable, no children are created, and exploration continues with another executable candidate. This Visual-Centric rule prevents hallucinated states from propagating and turns tool interaction into structured, feedback-driven exploration.

\noindent\textbf{Divergent Multi-Path Reasoning.} To preserve meaningful divergence across different paths, the tree applies an action deduplication rule. Before child nodes are instantiated, we merge redundant actions on the same evidence-tool pair, producing a unique action set for expansion. The resulting branches represent distinct tool-conditioned approaches to acquiring visual evidence rather than repeated executions of equivalent actions. This preserves multiple viable hypotheses, reduces premature commitment to the VLM's tool preference, and avoids execution loops with no new evidence.

\subsection{Tree Planner}
\label{3.3}

The Tree Planner schedules macro-level exploration over the Visual-Centric Tool-Evidence Tree. At each agentic cycle, it operates over the Tree, generates diverse actions for expandable nodes with verified visual evidence, ranks the global candidate pool, forwards the selected action to the Parallel Executor, and determines whether exploration should terminate. It consists of a Plan Generator, a Tool Selector, and a Terminate Decider.

\noindent\textbf{Plan Generator.} The Plan Generator formulates tool hypotheses through a state-conditioned brainstorming process. At the initial step ($t=0$), when the tree contains only the input image set $\mathrm{I}$, it produces $B$ diverse multi-step plans to provide broad tool coverage and lookahead:
\begin{align}
{(P_1, \dots, P_B)} \nonumber 
&= \text{PlanGenerator}(\mathrm{Q}, \mathrm{I}) \\
P_i  &= (a_{i, 1}, \dots, a_{i, n}) \quad \forall i = 1, \dots, B.
\end{align}
The first actions across the $B$ plans are constrained to invoke different tools, encouraging coverage of heterogeneous tool behaviors.

Whenever an executed node obtains new verified visual evidence, the Plan Generator is re-invoked in single-step mode to generate $K$ next-step actions conditioned on the updated tree:
\begin{align}
\mathcal{A}_t =\{a_t^1,\dots,a_t^K\} = \mathrm{PlanGenerator} (\mathrm{Q}, \mathrm{I}, \mathrm{Tree}).
\end{align}
Each action $a_t^k=(T_t^k,G_t^k)$ specifies a tool and a tool-level goal, and instantiates a child node under the node that provides the visual evidence. All VLM-based modules, including the Plan Generator, use the same frozen VLM. Their prompts are provided in Appendix A.

\noindent\textbf{Tool Selector.} The generated child nodes are added to a global pool of executable candidates. The Tool Selector uses the VLM to rank all executable candidate actions across all depths based on the current evidence-grounded tree state, and selects one action $a_t^\star$ for the Parallel Executor. This allows VTETree to switch among alternative evidence branches rather than following a fixed serial trajectory.

\begin{table*}[t]
\centering
\fontsize{9pt}{10pt}\selectfont
\setlength{\tabcolsep}{1mm}
\begin{tabular}{@{}l|ccc|ccc|ccc|ccc@{}}
\toprule
\multirow{2}{*}{Method}
& \multicolumn{3}{c|}{GPT-4o}
& \multicolumn{3}{c|}{GPT-4.1}
& \multicolumn{3}{c|}{Qwen2.5-VL-72B-Instruct}
& \multicolumn{3}{c}{Qwen2.5-VL-7B-Instruct} \\
\cmidrule(lr){2-4}
\cmidrule(lr){5-7}
\cmidrule(lr){8-10}
\cmidrule(lr){11-13}
& VStar & HRBench4K & Blind
& VStar & HRBench4K & Blind
& VStar & HRBench4K & Blind
& VStar & HRBench4K & Blind \\
\midrule
Direct
& 66.0 & 70.1 & 52.9
& 68.1 & 71.8 & 63.5
& 82.2 & 77.1 & 62.4
& 76.4 & 68.6 & 53.7 \\

VSP
& 80.1 & 71.5 & 47.0
& 81.7 & 72.9 & 51.2
& 68.1 & 68.4 & 55.1
& 63.9 & 53.3 & 33.1 \\

OctoTools
& 63.9 & 67.0 & 46.7
& 68.6 & 67.8 & 60.6
& 65.4 & 72.5 & 58.4
& 60.2 & 64.5 & 47.2 \\

PyVision
& 66.0 & 65.3 & 54.4
& 78.0 & 75.3 & 67.4
& 72.3 & 67.4 & 46.1
& 65.4 & 56.9 & 30.3 \\

VTETree
& \textbf{83.8} & \textbf{74.1} & \textbf{59.8}
& \textbf{86.9} & \textbf{77.4} & \textbf{70.5}
& \textbf{88.5} & \textbf{77.6} & \textbf{62.6}
& \textbf{82.7} & \textbf{71.4} & \textbf{54.3} \\
\bottomrule
\end{tabular}
\caption{Main results (\%) on visual perception benchmarks.}
\label{tab:main-perception}
\end{table*}

\begin{table*}[t]
\centering
\fontsize{9pt}{10pt}\selectfont
\setlength{\tabcolsep}{1mm}
\begin{tabular}{@{}l|cc|cc|cc|cc@{}}
\toprule
\multirow{2}{*}{Method}
& \multicolumn{2}{c|}{GPT-4o}
& \multicolumn{2}{c|}{GPT-4.1}
& \multicolumn{2}{c|}{Qwen2.5-VL-72B-Instruct}
& \multicolumn{2}{c}{Qwen2.5-VL-7B-Instruct} \\
\cmidrule(lr){2-3}
\cmidrule(lr){4-5}
\cmidrule(lr){6-7}
\cmidrule(lr){8-9}
& MathVista & MathVision
& MathVista & MathVision
& MathVista & MathVision
& MathVista & MathVision \\
\midrule
CoT
& 64.7 & 31.9
& 71.8 & 47.0
& 74.7 & 33.6
& 67.4 & 26.0 \\

VSP
& 54.7 & 27.3
& 65.0 & 32.9
& 68.6 & 36.8
& 52.2 & 19.1 \\

OctoTools
& 61.6 & 33.9
& 69.9 & 47.4
& 69.8 & \textbf{39.5}
& 61.3 & 20.4 \\

PyVision
& 58.6 & 29.3
& 72.2 & \textbf{51.3}
& 72.5 & 35.2
& 49.2 & 19.1 \\

VTETree
& \textbf{66.2} & \textbf{35.2}
& \textbf{73.8} & \textbf{51.3}
& \textbf{75.4} & \textbf{39.5}
& \textbf{67.6} & \textbf{28.9} \\
\bottomrule
\end{tabular}
\caption{Main results (\%) on image-based mathematical reasoning benchmarks.}
\label{tab:main-math}
\end{table*}

\noindent\textbf{Terminate Decider.} After each execution cycle, the Terminate Decider inspects the accumulated tree evidence and stops when a valid answer is available, no executable candidates remain, or the predefined inference budget is exhausted.

\subsection{Parallel Executor}
\label{3.4}

The Parallel Executor performs micro-level exploration of tool operations by instantiating the selected action with semantically diverse commands and executing them in parallel. Comparing outputs under different semantic options and parameter configurations within the same inference cycle creates a parallel contrast that makes tool capability boundaries and internal preferences observable, rather than merely increasing the number of samples. It consists of a Parallel Command Generator and a Verifier.

\noindent\textbf{Parallel Command Generator.} Given the action $a_t^\star$ selected by the Tool Selector, the Parallel Command Generator expands it into $M$ diverse executable variants by adjusting applicable semantic options and operational parameters:
\begin{align}
\mathcal{C}_t = \{cmd_1, \dots, cmd_M\} = \text{CommandGenerator}(\mathrm{Q},\mathrm{I},a_t^\star)
\end{align}
This expansion is applied only to tools with adjustable configurations, such as the label sets and thresholds of object detectors. The Command Generator is implemented by the frozen VLM. All commands in $\mathcal{C}_t$ are executed in parallel, and their visual outputs are merged and passed to the Verifier.

\noindent\textbf{Verifier.} The Verifier receives the merged visual outputs from all $M$ parallel executions. Unlike textual verifiers that audit logical consistency, visual verification must account for perceptual uncertainty in tool outputs. Prior work~\cite{liao2025can} shows that VLMs verify more reliably when provided with localized cropped patches rather than raw images alone. Accordingly, the Verifier directly evaluates each tool-generated visual output for \textit{helpfulness}, removes irrelevant or uninformative evidence, and re-labels and groups them to correct noisy descriptions and eliminate redundancy. By design, the Verifier is recall-oriented, which prioritizes retaining potentially useful visual cues while filtering out irrelevant outputs to reduce context load. The resulting verifier-accepted evidence set is stored as the multimodal state $S$ of the corresponding node, making it eligible for expansion.

\subsection{Hierarchical Tool Card}
\label{3.5}
The Planner and Executor require different levels of tool information: high-level capabilities for planning and detailed specifications for execution. Existing planner-based agents combine them in a monolithic tool card, introducing redundant context that can destabilize tool selection. VTETree instead adopts a Hierarchical Tool Card with two role-specific layers: a Planner Level with tool semantics and capability boundaries, and an Executor Level with operational specifications. This separation stabilizes planning and execution. Full tool cards are provided in Appendix A.

\begin{figure*}[!t]
  \centering
  \begin{subfigure}[t]{\linewidth}
    \centering
    \includegraphics[width=0.95\linewidth]{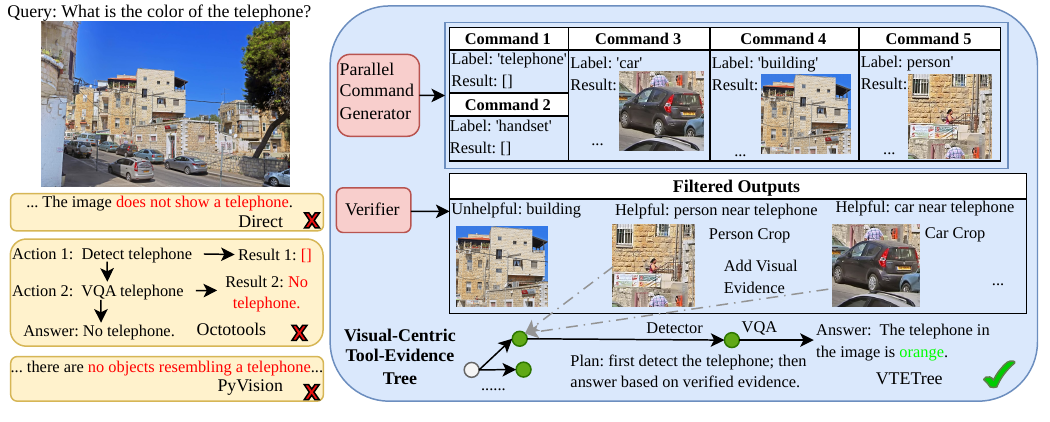}
    \caption{Expanded search space for detection through the Parallel Executor.}
    \label{fig:case-telephone}
  \end{subfigure}
  \par
  \begin{subfigure}[t]{\linewidth}
    \centering
    \includegraphics[width=0.95\linewidth]{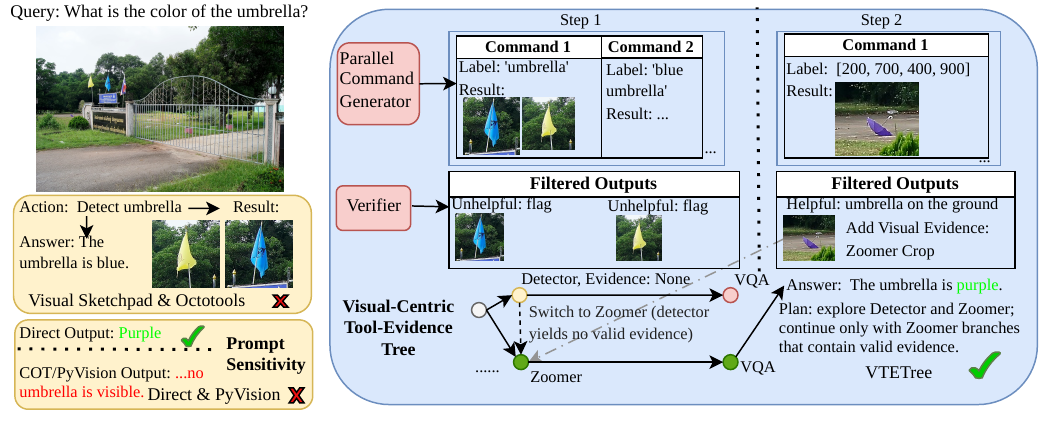}
    \caption{Reliable tool switching when initial attempts fail.}
    \label{fig:case-umbrella}
  \end{subfigure}

  \caption{Two qualitative case studies on VStarBench.}
  \label{fig:qualitative-cases}
\end{figure*}

\section{Experiments}
\label{sec:Experiments}
\subsection{Setup}
\label{setup}

\noindent\textbf{Benchmarks.} We evaluate on five benchmarks across two categories: (1) Image perception benchmarks including VStarBench \cite{wu2024v}, HRBench4K \cite{wang2025divide}, and a subset of VLMsAreBlind \cite{rahmanzadehgervi2024vision} (sampled one item per prompt/DPI). (2) Image-based mathematical reasoning benchmarks MathVista \cite{lu2023mathvista} and MathVision\_MINI \cite{wang2024measuring}.
Details and subset information are provided in Appendix B.

\noindent\textbf{Models.} For generalization, we deploy VTETree  on both closed-source and open-source VLMs: (1) Closed-Source: GPT-4o and GPT-4.1; (2) Open-Source: Qwen2.5-VL-72B-Instruct and Qwen2.5-VL-7B-Instruct.

\noindent\textbf{Baselines.} We compare VTETree against three categories of methods: (1) Direct Baseline: Direct Prompting; (2) Tool-Calling Agents: VisualSketchpad (ReAct-style) \cite{hu2024visual} and OctoTools (Planner-Verifier-style) \cite{lu2025octotools}; (3) Code-Reasoning Agents: PyVision \cite{zhao2025pyvision}. These baselines cover the major visual agentic paradigms. 

\noindent\textbf{Metrics.} Accuracy is the primary metric across all benchmarks. We further include a cost analysis of time and tokens. 

\noindent\textbf{Tool List.} VTETree supports two categories of tools: (1) \textbf{Specialist visual tools}, including detection (Grounding DINO~\cite{liu2024grounding}), segmentation (SAM 2~\cite{ravi2024sam}), and depth estimation (DepthAnything~\cite{yang2024depth}); (2) \textbf{VLM-as-Tool} modules, including a Python code generator, Zoomer, and Image VQA.  All tools are frozen. VisualSketchpad and OctoTools share the \textbf{same full toolset} including Zoomer and Image VQA, while PyVision retains its original Python-only setup.

\subsection{Main Results}

We evaluate whether VTETree improves both visual perception and visual reasoning through visual evidence and structured tool exploration. VStarBench and HRBench4K focus on high-resolution perception where fine-grained visual cues are critical but often missed. VLMsAreBlind exposes such perception flaws through specifically designed tasks such as circle overlap. MathVista and MathVision\_MINI further assess whether the verified visual evidence can improve visual reasoning. Additional benchmarks, baselines and multi-run variance results are in Appendix C, while reproducibility details and evaluation protocols are in Appendix~F.

\textbf{Strong perception performance.}
In Table~\ref{tab:main-perception}, VTETree achieves the best results on the perception benchmarks, reaching 83.8/74.1 with GPT-4o and 86.9/77.4 with GPT-4.1 on VStarBench/HRBench4K. It consistently surpasses baselines, showing that evidence-grounded tool exploration mitigates perception failures from tool unawareness.

\textbf{Consistent gains across tasks and models.}
VTETree improves performance across all five benchmarks and all four backbone VLMs. Beyond high-resolution perception, it reaches 59.8 and 70.5 on the VLMsAreBlind subset with GPT-4o and GPT-4.1, respectively. It also achieves the best or tied-best results on the mathematical reasoning benchmarks, including 66.2/35.2 with GPT-4o and 73.8/51.3 with GPT-4.1 on MathVista/MathVision\_MINI, as shown in Table~\ref{tab:main-math}. These results demonstrate that the benefits of verified visual evidence generalize beyond perception-intensive tasks.

\textbf{Architecture-level robustness at the 7B scale.}
With Qwen2.5-VL-7B-Instruct, several serial agents fall below direct prompting. In contrast, VTETree provides consistent gains across both perception and reasoning benchmarks, indicating that its explicit evidence structure offloads strategic and perceptual complexity from the frozen VLM.

\subsection{Analysis}

\noindent\textbf{Cost and Efficiency Analysis.} To test whether VTETree's gains stem from extra compute, we scale baselines via self-consistency (SC) to match or exceed VTETree's token usage on VStarBench, GPT-4.1. Table~\ref{table_time} shows that SC yields modest gains but all baselines remain below VTETree. Furthermore, under a stricter cap with 18k tokens, 5 tool calls, and 60s at maximum, VTETree still leads at $74.9\%$,  outperforming all baselines. More cost results on HRBench4K are shown in Appendix C.

\paragraph{Case Study.} Figure~\ref{fig:qualitative-cases} illustrates VTETree's two levels of exploration using two VStarBench examples with Qwen2.5-VL-7B-Instruct. In Fig.~\ref{fig:case-telephone}, parallel commands recover indirectly relevant visual evidence after the target label fails, whereas serial agents prematurely conclude that the telephone is absent. In Fig.~\ref{fig:case-umbrella}, the evidence tree switches from the failed Detector branch to the Zoomer branch and obtains valid evidence. Additional cases are in Appendix D.

\begin{table}[tb]
\centering
\fontsize{9pt}{10pt}\selectfont
\setlength{\tabcolsep}{1mm}
\begin{tabular}{c | c c c c}
\toprule
 & VSP & OctoTools & PyVision & VTETree \\
\midrule
Tokens / run & 21222.3 & 36677.0 & 7981.6 & 29291.8\\
runs (SC) & 2 & 1 & 4 & 1\\
Total tokens / input & 42444.6 & 36677.0 & 31926.4 & 29291.8\\
SC  accuracy & 82.7 & 68.6 & 80.1 & \textbf{86.9}\\
Single-run accuracy & 81.7 & 68.6 & 78.0 & 86.9\\
Budget-capped acc. & 67.0 & 63.9 & 71.7 & \textbf{74.9} \\
Time / run (s) & 79.64 & 51.99 & 25.89 & 77.45 \\
\bottomrule
\end{tabular}
\caption{Cost and Efficiency on VStarBench with GPT-4.1}
\label{table_time}
\end{table}

\noindent\textbf{Tool-Selection Patterns and Scalability.}
Table~\ref{tab:stats-coverage} reports tool-selection statistics on VStarBench with GPT-4o. It measures overall occurrence ($p^{\mathrm{all}}$), occurrence at depth-1 ($p^{\mathrm{ori}}$), first-step usage ($p^{1}$), and post-failure second-step usage ($p^{2}$, over 75 first-step failures). VTETree selects task-aligned Detector or Zoomer in $100\%$ of initial calls and $89.3\%$ of post-failure calls, demonstrating a stable expected strategy. Even after adding 15 virtual tools from ToolBench~\cite{qin2023toolllm}, it still prioritizes Detector and Zoomer as in $p^{1}_{\mathrm{gen}}$, confirming robust scheduling in expanded tool spaces. Full virtual tool list is in Appendix E.

\noindent\textbf{Quantifying Tool-Unawareness Mitigation.}
We directly measure both failure modes on VStarBench (GPT-4.1), counting a crop as valid if it covers $\ge 90\%$ of a ground-truth box. For tool-preference recovery, increasing $M$ from $1$ to $5$ raises the valid-call rate from $54.3\%$ to $70.5\%$, showing the effect of the Parallel Executor on tool-preference unawareness. For tool cooperation, we check whether downstream Image VQA receives valid Detector/Zoomer crops, and VTETree reaches $73.8\%$ vs.\ $64.9\%$ for OctoTools.

\begin{table}[tb]
\centering
\fontsize{9pt}{10pt}\selectfont
\setlength{\tabcolsep}{1mm}
\begin{tabular}{@{}l|ccccc@{}}
\toprule
Tool Type
& $p^{\mathrm{all}}$
& $p^{\mathrm{ori}}$
& $p^{1}$
& $p^2$ ($n{=}75$)
& $p^{1}_{\mathrm{gen}}$ \\
\midrule
Detector
& 100.0\%
& 100.0\%
& \textbf{97.9\%}
& 0.0\%
& 93.7\% \\

Zoomer
& 100.0\%
& 99.0\%
& 2.1\%
& \textbf{89.3\%}
& 6.3\% \\

Image VQA
& 99.0\%
& 0.0\%
& 0.0\%
& 0.0\%
& 0.0\% \\

Depth Estimator
& 18.8\%
& 18.8\%
& 0.0\%
& 10.7\%
& 0.0\% \\

Segmentation
& 80.1\%
& 80.1\%
& 0.0\%
& 0.0\%
& 0.0\% \\

Others
& 0.5\%
& 0.0\%
& 0.0\%
& 0.0\%
& 0.0\% \\
\bottomrule
\end{tabular}
\caption{Tool usage statistics on VStarBench.}
\label{tab:stats-coverage}
\end{table}

\begin{table}[tb]
\centering
\fontsize{9pt}{10pt}\selectfont
\setlength{\tabcolsep}{1mm}
\begin{tabular}{@{}l|ccccccc@{}}
\toprule
Variant & Direct & SC-5 & ToT & ACE & LATS & ToolTree & VTETree \\
\midrule
VStar & 68.1 & 70.7 & 64.4 & 65.4 & 75.9 & 72.8 & \textbf{86.9} \\
\bottomrule
\end{tabular}
\caption{Comparison with text and tree-search methods.}
\label{tab:text}
\end{table}

\noindent\textbf{Comparison with Text and Tree-Search Methods.} We compare VTETree under GPT-4.1 against text methods, including self-consistency~\cite{wang2022self}, ToT~\cite{yao2023tree}, reflection-based ACE~\cite{zhang2025agentic} and tree-search agents (LATS~\cite{zhou2023language} and MCTS-based ToolTree~\cite{yang2026tooltree}). 
As shown in Table~\ref{tab:text}, text-based and tree-search baselines yield limited gain. Trace analysis confirms that VTETree achieves higher full-target acquisition, with $\ge 90\%$ GT-box coverage in $74.3\%$ vs.\ $44.0\%$ for ToolTree by preserving multiple visual evidence paths. Details and cost-matched ToT baselines are in Appendix C.

\begin{table}[tb]
\centering
{
\fontsize{9pt}{10pt}\selectfont
\setlength{\tabcolsep}{1mm}

\begin{tabular}{@{}lccccc@{}}
\toprule
Dataset & w/o Tree Expansion Rule & $B{=}1$ & $B{=}2$ & $B{=}3$ & $B{=}4$ \\
\midrule
MathVista
& 64.3
& 63.9
& 65.1
& \textbf{66.2}
& 65.7 \\
VStar
& 75.9
& 81.2
& 82.7
& \textbf{83.8}
& \textbf{83.8} \\
\bottomrule
\end{tabular}
}
\smallskip
\\(a) Visual-Centric Tool-Evidence Tree
\smallskip
{
\fontsize{9pt}{10pt}\selectfont
\setlength{\tabcolsep}{1mm}
\begin{tabular}{@{}lcccc@{}}
\toprule
Dataset & $M{=}1$ & $M{=}3$ & $M{=}5$ & w/o Verifier \\
\midrule
MathVista
& 61.3
& 65.4
& \textbf{66.2}
& 62.6 \\
VStar
& 80.6
& 81.7
& \textbf{83.8}
& 73.3 \\
\bottomrule
\end{tabular}
}
\\(b) Parallel Executor
\smallskip
{
\fontsize{9pt}{10pt}\selectfont
\setlength{\tabcolsep}{1mm}
\begin{tabular}{@{}lcccc@{}}
\toprule
Dataset  & Full & w/o Plan Gen. & w/o Selector & w/o Tool Card\\
\midrule
MathVista
& \textbf{66.2}
& 61.4
& 63.6
& 65.9 \\
VStar
& \textbf{83.8}
& 73.8
& 80.6
& 82.7 \\
\bottomrule
\end{tabular}
}
\\(c) Planner and Tool Card

\caption{Component ablations on GPT-4o. }
\label{tab:ablation-components}
\end{table}

\subsection{Ablation}

\noindent\textbf{Component Ablations.}
Table~\ref{tab:ablation-components} presents component ablations on GPT-4o. Increasing tree width improves performance, while expanding empty or unverified nodes degrades it, validating the tree expansion rule. Increasing parallel commands $M$ also improves both benchmarks, while removing the Plan Generator, Selector, or Hierarchical Tool Card degrades performance. These validate our pre-selected configuration ($B{=}3, M{=}5$). Appendix C further shows larger branching gains on Qwen2.5-VL-7B-Instruct with weaker planning capability, and performance degradation when flattening the final context after tree-guided acquisition.

\noindent\textbf{Verifier.}
Table~\ref{tab:ablation-components}(b) shows that removing the Verifier reduces accuracy. For further analysis on VStarBench (GPT-4.1), labeling a candidate crop positive if it covers $\ge 90\%$ of a ground-truth box, the Verifier retains $99.07\%$ of positives and rejects $59.12\%$ of negatives, matching its recall-oriented design. Further comparisons using different VLMs for the Verifier are provided in Appendix C.

\begin{table}[t]
\centering
{\fontsize{9pt}{10pt}\selectfont
\setlength{\tabcolsep}{1mm}
\begin{tabular}{@{}llcccc@{}}
\toprule
Method & Experts
& \multicolumn{2}{c}{VStar}
& \multicolumn{2}{c}{MathVista} \\
\cmidrule(lr){3-4}
\cmidrule(l){5-6}
& & gpt-4.1 & gpt-4o & gpt-4.1 & gpt-4o \\
\midrule
PyVision
& w/o
& \textbf{78.0} & 66.0
& \textbf{72.2} & 58.6 \\
& w/
& 74.9 & \textbf{68.1}
& 71.7 & \textbf{60.8} \\
\midrule
VTETree
& w/o
& 80.6 & 71.7
& 73.1 & 64.3 \\
& w/
& \textbf{86.9} & \textbf{83.8}
& \textbf{73.8} & \textbf{66.2} \\
\bottomrule
\end{tabular}
}
\caption{Effect of visual experts on PyVision and VTETree.}
\label{tab:ablation-expert}
\end{table}

\noindent\textbf{Effect of Experts.} To separate the contribution of specialist visual tools from that of architectural design, we evaluate "PyVision with experts" and "VTETree without experts", using PyVision's original setup as the reference. Table~\ref{tab:ablation-expert} shows that VTETree without experts still outperforms PyVision, whereas adding experts to PyVision yields limited or negative gains. Thus, specialist visual tools alone neither explain VTETree's improvements nor mitigate tool unawareness.

\section{Conclusion and Limitations}
\label{sec:Conclusion}

In this work, we introduce VTETree, a training-free framework that mitigates dual-level tool unawareness by organizing verified visual evidence in a tree with parallel execution. VTETree improves visual perception and reasoning across VLM agents, demonstrating the effectiveness of evidence organization. Despite these improvements, it incurs additional wall-clock latency. Moreover, extending VTETree to broader tool types and modalities such as video remains future work.

\bibliography{aaai2027}

\newpage

\appendix

\section{Supplementary Material}
\subsection{A. Prompts}
\label{sec:prompts}

Here we provide the prompt in our architecture. We use the same module-specific prompt templates across all evaluated benchmarks, except for the final-answer instruction. The only difference exists in the final answer generation, since we find that the direct answer format (Please directly answer the question) fits better for VStarBench with Qwen model, while the COT format (Please answer the question step by step) fits all of others better.

We provide the prompts of all the core modules in our architecture. For the image centric tree planner, We present the prompt of Plan Generator in figure \ref{plangenerator},  Plan selector in figure \ref{planselect}, and terminate decider in figure \ref{terminate}. For the parallel executor, we provide the Command Generator in figure \ref{commandgenerator}, Verifier and grouping in figure \ref{verify},\ref{grouping}. All of these remain static for different tasks.

We also introduce the Hierarchical Tool Card to separate the tool card into two levels of information. Here we list all of the six tool used in our experiment for evaluation. All the tools contain the tool\_description, input\_types, output\_types and demo\_commands. Some of them would contain additionally plan\_instruction and command\_instruction, together with the diverse\_instruction to guide the parallel command generation.  All of those are provided in figure \ref{special1}, \ref{special2} and figure \ref{llmastool1}, \ref{llmastool2}.

Algorithm~\ref{alg:vtetree} summarizes the complete inference procedure of VTETree. The root node is initialized with the input images, and the first actions of $B$ tool-diverse plans are instantiated as executable candidates. At each inference step, the Tool Selector chooses one candidate, while the Parallel Executor generates and executes $M$ operational variants and verifies their outputs. Only nodes containing valid visual evidence are expanded with new deduplicated actions; nodes producing empty, invalid, or text-only outputs remain non-expandable. The process stops when sufficient evidence is available, no executable candidate remains, or the inference budget $L$ is reached.

\begin{algorithm}[t]
\caption{VTETree Inference}
\label{alg:vtetree}
\begin{algorithmic}[1]

\REQUIRE Question $Q$, image set $I$, tree width $B$,
parallel command count $M$, and inference budget $L$
\ENSURE Final answer

\STATE A node is $n=(P,T,G,S,C)$ with executable flag $e(n)$.
\STATE Initialize the root node
$n_0=(\varnothing,\varnothing,\varnothing,I,\varnothing)$
and set $e(n_0)\leftarrow\texttt{false}$.

\STATE $(P_1,\ldots,P_B)
\leftarrow \textsc{PlanGenerator}(Q,I)$,
where $P_i=(a_{i,1},\ldots,a_{i,m_i})$.

\STATE $\mathcal{G}\leftarrow
\{n_0\}\cup
\textsc{Instantiate}
(\{a_{i,1}\}_{i=1}^{B},n_0,e=\texttt{true})$.

\FOR{$t=1$ to $L$}

    \STATE $(A_t,n_t)
    \leftarrow \textsc{ToolSelector}(Q,I,\mathcal{G})$
    \STATE $e(n_t)\leftarrow\texttt{false}$

    \STATE $\mathcal{C}_t=\{cmd_i\}_{i=1}^{M}
    \leftarrow
    \textsc{CommandGenerator}(Q,I,A_t)$

    \STATE $R_t\leftarrow
    \textsc{ParallelExecute}(\mathcal{C}_t)$

    \STATE $S(n_t)\leftarrow
    \textsc{Verifier}(Q,I,R_t)$

    \IF{$\textsc{Valid}(S(n_t))$}

        \STATE $V_t\leftarrow
        \textsc{PlanGenerator}(Q,I,\mathcal{G},n_t)$

        \STATE
        $U_t=\{u_{t,j}\}_{j=1}^{K_t}
        \leftarrow\textsc{Dedup}(V_t)$,
        where $K_t\leq B$

        \STATE $\mathcal{G}\leftarrow
        \mathcal{G}\cup
        \textsc{Instantiate}
        (U_t,n_t,e=\texttt{true})$

    \ENDIF

    \IF{$\textsc{Terminate}(\mathcal{G})$}
        \STATE \textbf{break}
    \ELSIF{$\nexists n\in\mathcal{G}:e(n)=\texttt{true}$}
        \STATE \textbf{break}
    \ENDIF

\ENDFOR

\STATE \textbf{return}
$\textsc{AnswerGenerator}(Q,I,\mathcal{G})$

\end{algorithmic}
\end{algorithm}

\subsection{B. Dataset Statistics and Description}

Table \ref{tab:desc} and \ref{tab:desc_blind} show the statistics of the benchmarks, including the VStarBench \cite{wu2024v}, MathVista \cite{lu2023mathvista} and MathVision\_MINI \cite{wang2024measuring}. We also give a detailed description of the benchmark.

VStarBench is a benchmark to quantitatively evaluate MLLMs’ ability in challenging scenarios where the image contains abundant and complex information and the visual information needed might not be easily found. It's built on SA-1B dataset with 191 high-resolution images with an average image resolution of 2246×1582. The benchmark contains two sub-tasks: attribute recognition and spatial relationship reasoning. The attribute recognition task has 115 samples and requires the model to recognize a certain type of attribute (e.g. color, material) of an object. The spatial relationship reasoning task has 76 samples and asks the model to determine the relative spatial relationship between two objects. It can mainly evaluate the specific tool utilization ability of the visual agent model. The optimal strategy is largely fixed: use the Detector to locate targets, fall back to the Zoomer when Detector fails, and finally apply Segmentation for auxiliary cues or directly invoke VQA for answering. 

\begin{table}[t]
\centering
\begin{tabular}{l r}
\toprule
Dataset & size \\
\midrule
VStarBench & 191 \\
\quad Attribution & 115 \\
\quad Spatial & 76 \\
\midrule
HRBench4K & 800 \\
\quad FSP & 400 \\
\quad FCP & 400 \\
\midrule
MathVision\_MINI & 304 \\
\midrule
MathVista & 1000 \\
\quad {\small textbook question answering (TQA)} & 158 \\
\quad {\small visual question answering (VQA)} & 179 \\
\quad {\small geometry problem solving (GPS)} & 208 \\
\quad {\small math word problem (MWP)} & 186 \\ 
\quad {\small figure question answering (FQA)} & 269 \\
\bottomrule
\end{tabular}
\caption{Data statistics 1}
\label{tab:desc}
\end{table}

\begin{table}[t]
\centering
\begin{tabular}{c | c c}
\toprule
name & full & subset \\
\midrule
{\small \shortstack{Line Plot Intersections \\(2 prompt/3 dpi/2 linewidth)}} & 3600 & 300 \\
\midrule
{\small \shortstack{Touching Circles \\ (2 prompt/3 dpi)}} & 1344 & 224 \\
\midrule
{\small \shortstack{Subway Connections \\ (4 prompt/2 dpi)}} & 720 & 90 \\
\midrule
{\small \shortstack{Circled Letter \\ (2 prompt/3 line-thickness)}} & 624 & 104 \\
\midrule
{\small \shortstack{Olympic Counting - Circles \\ (2 prompt/3 dpi)}} & 480 & 80 \\
\midrule
{\small \shortstack{Olympic Counting - Pentagons \\ (2 prompt/3 dpi)}} & 480 & 80 \\
\midrule
{\small \shortstack{Counting Grid - Word Grids \\ (2 prompt/3 dpi)}} & 264 & 44 \\
\midrule
{\small \shortstack{Counting Grid - Blank Grids \\ (2 prompt/3 dpi)}} & 264 & 44 \\
\midrule
{\small \shortstack{Nested Squares \\ (2 prompt/3 line\_thickness)}} & 240 & 40 \\
\bottomrule
\end{tabular}
\caption{Data statistics in blind subset}
\label{tab:desc_blind}
\end{table}

HRBench 4K is another high resolution image perception benchmark as VStarBench. It's built on HR-Bench 8K with 8K-resolution images collected from DIV8K and the Internet, cropping 8K images around relevant objects produces HR-Bench 4K. It also includes Fine-grained Single-instance Perception (FSP) and Finegrained Cross-instance Perception (FCP) tasks, matching the attribution/spatial setting as VStarBench. Totally, this bench contains 800 different examples, together with 400 FSP examples and 400 FCP examples.

VLMsAreBlind is a benchmark designed to evaluate low-level visual perception in vision-language models through simple geometric tasks such as detecting intersections, identifying circled characters, and counting overlapping shapes. These tasks expose fundamental image perception flaws of VLMs, and our improved performance on this benchmark demonstrates that our method effectively mitigates these perception failures through mitigating tool unawareness and better captures fine-grained visual details. The full original benchmarks contain 8016 items in total, but some of the item remain in the similar image with difference only in prompts (e.g. Count total number of squares in the image. v.s. How many squares are in the image?) or image generation parameters (e.g., dpi or line thickness). We therefore construct a subset by grouping together samples that share the same underlying image but differ only in prompts or rendering parameters (e.g., dpi or line thickness), and randomly selecting one sample from each group. We select one sample from each group using a fixed random seed of 42. This results in a subset of 1006 items that preserves all distinct image instances in the benchmark. The detailed statistics of each task in the selected subset are summarized in Table \ref{tab:desc_blind}.

MathVista is a Mathematical reasoning benchmark in Visual contexts. It mainly focus on five primary tasks: figure question answering (FQA), geometry problem solving (GPS), math word problem (MWP), textbook question answering (TQA), and visual question answering (VQA). It encompass a diverse array of visual contexts, including natural images, geometry diagrams, abstract scenes, synthetic scenes, as well as various figures, charts, and plots. It can mainly evaluate the general tool utilization ability of the visual agent model. For example, the counting problem in VQA may need the detector and zoomer as assistant, while the calculation and geometric problem may need the python code generator for deterministic calculation. Image VQA tool with COT prompt is another choice for direct reasoning in the long context.

MathVision is another Mathematical reasoning benchmark in Visual contexts inspired from MathVista. It observed that the range of subjects of existing benchmarks remains limited and the questions are quite limited in question types and contents. Therefore, they introduce a new benchmark, carefully selected from 19 real-world math competitions, with higher difficulty and wider range. We use the smaller test set of 304 questions for quick evaluation.

\begin{table}[tb]
\centering
\fontsize{9pt}{10pt}\selectfont
\setlength{\tabcolsep}{1mm}

\begin{tabular}{c c |c c c c c c c }
\toprule

\multirow{2}{*}{Model} & \multirow{2}{*}{Method} &
\multicolumn{3}{c|}{\textbf{Vstar}} &
\multicolumn{3}{c}{\textbf{HRBench4K }}  \\
\cmidrule(lr){3-5} \cmidrule(lr){6-8}
 & & Attr & Pos & ALL & FSP & FCP & ALL\\

\midrule
\multirow{5}*{GPT-4o} & Direct & 68.7 & 61.8 & 66.0 & 72.8 & 67.5 & 70.1 \\
& VSP & 83.5 & 75.0 & 80.1  & \textbf{84.3} & 58.8 & 71.5 \\
& Octotools & 66.1 & 60.5 & 63.9   & 70.7 & 63.3 & 67.0 \\
& Pyvision & 63.5 & 69.7 & 66.0 & 63.3 & 67.3 & 65.3\\
& VTETree (Ours) & \textbf{87.0}  & \textbf{78.9} & \textbf{83.8} & 79.0  & \textbf{69.3} & \textbf{74.1}\\
\midrule
\multirow{5}*{GPT-4.1} & Direct & 68.7 & 67.1 & 68.1 & 73.3 & 70.3 & 71.8 \\
& VSP & 85.2 & 76.3 &  81.7  & \textbf{81.8} & 64.0 &  72.9 \\
& Octotools & 70.4 & 65.8 & 68.6 & 71.0 & 64.5 & 67.8  \\
& Pyvision & 74.8 & 82.9 & 78.0  & 76.3 & \textbf{74.3} & 75.3 \\
& VTETree (Ours) & \textbf{87.8} & \textbf{85.5} & \textbf{86.9} & 80.5 & \textbf{74.3} & \textbf{77.4} \\
\midrule
\multirow{5}{*}{\shortstack{Qwen2.5-\\VL-72B-\\Instruct}} & Direct & 78.3 & \textbf{88.2} & 82.2 & 85.3 & 66.8 & 77.1 \\
& VSP & 69.6 & 65.8 & 68.1 & 80.5 & 56.3 & 68.4 \\
& Octotools & 69.6& 59.2 & 65.4 & 79.0 & 66.0 & 72.5\\
& Pyvision & 73.9 & 69.7 & 72.3 & 69.3 & 65.5 & 67.4\\
& VTETree (Ours) & \textbf{90.4} & 85.5 & \textbf{88.5} & \textbf{87.5} & \textbf{67.8} & \textbf{77.6} \\
\midrule
\multirow{5}{*}{\shortstack{Qwen2.5-\\VL-7B-\\Instruct}} & Direct & 77.4 & \textbf{75.0} &  76.4 & 86.0 & 51.3 & 68.6 \\
& VSP & 68.7 & 56.6 & 63.9  & 61.8 & 44.8 & 53.3 \\
& Octotools & 60.0 & 60.5 & 60.2 & 71.3 & \textbf{57.8} & 64.5\\
& Pyvision & 60.0  & 73.7 & 65.4 & 60.0 & 53.8 & 56.9 \\
& VTETree (Ours) & \textbf{87.8} & \textbf{75.0} & \textbf{82.7} & \textbf{88.0} & 54.8 & \textbf{71.4}\\
\bottomrule

\end{tabular}
\caption{Results of 2 high-resolution image perception benchmarks}
\label{table10.1}
\end{table}

\begin{table}[t]
\centering
\fontsize{9pt}{10pt}\selectfont
\setlength{\tabcolsep}{1mm}
\begin{tabular}{lcccccc}
\toprule
& \multicolumn{3}{c}{VStarBench}
& \multicolumn{3}{c}{HRBench4K} \\
\cmidrule(lr){2-4}
\cmidrule(lr){5-7}
Method
& Acc. & Tokens & Time (s)
& Acc. & Tokens & Time (s) \\
\midrule
Direct
& 68.1 & 1186.7 & 5.58
& 71.8 & 1074.5 & 8.04 \\

ToT-BFS
& 69.6 & 36204.3 & 142.03
& 72.5 & 30636.1 & 182.76 \\

ToT-Select
& 64.4 & 6732.4 & 24.84
& 67.3 & 5401.0 & 21.52 \\

VTETree
& \textbf{86.9} & 29291.8 & 77.45
& \textbf{77.4} & 37351.7 & 109.29 \\
\bottomrule
\end{tabular}
\caption{Comparison with text-centric tree baselines using
GPT-4.1. ToT-BFS uses $(T,k,b)=(3,2,4)$, denoting search
depth, branches per state, and beam size, respectively.}
\label{tab:text_centric_extended}
\end{table}

\begin{table*}[tb]

\centering
\fontsize{9pt}{10pt}\selectfont
\setlength{\tabcolsep}{1mm}
\begin{tabular}{c c |c c c c c c c}
\toprule
\multirow{2}{*}{Model} & \multirow{2}{*}{Method} &
\multicolumn{6}{c|}{\textbf{MathVista}} &
\multicolumn{1}{c}{\textbf{MathVision\_MINI }} \\
\cmidrule(lr){3-8} \cmidrule(lr){9-9}
 & & TQA & VQA & GPS & MWP & FQA & ALL & ALL \\
\midrule
\multirow{5}*{GPT-4o} & COT & 72.8 & 55.3 & 63.9 & 69.4 & \textbf{63.6} & 64.7 & 31.9\\
& VisualSketchpad & 70.3 & 44.1 & 55.3 & 52.7 & 53.5 & 54.7 & 27.3\\
& Octotools & 70.9 & 52.0 & 60.1 & 62.4 & 63.2 & 61.6 & 33.9 \\
& Pyvision & 70.9 & 49.2 & 62.0 & 60.8 & 53.5 & 58.6& 29.3\\
& VTETree (Ours) & \textbf{73.4} & \textbf{59.8} & \textbf{67.8} & \textbf{71.0} & 61.7 & \textbf{66.2}& \textbf{35.2}\\
\midrule
\multirow{5}*{GPT-4.1} & COT & 77.2 & 57.5 & 74.5 & 73.7 & 74.7 & 71.8  & 47.0\\
& VisualSketchpad & 75.9 & 54.7 & 68.3 & 58.1 & 67.7 & 65.0 & 32.9\\
& Octotools & 72.8 & 53.6 & 74.5 & 69.4 & 75.8 & 69.9 & 47.4\\
& Pyvision & 74.7 & 52.5 & 78.8 & \textbf{78.5} & 74.3 & 72.2 & \textbf{51.3} \\
& VTETree (Ours) & \textbf{79.1} & \textbf{58.6} & \textbf{82.7} & 70.4 & \textbf{76.2} & \textbf{73.8} & \textbf{51.3}\\
\midrule
\multirow{5}{*}{\shortstack{Qwen2.5-VL-\\72B-Instruct}} 
& COT & 72.2 & 59.2 & 82.2 & 76.9 & \textbf{79.2} & 74.7& 33.6\\
& VisualSketchpad & 75.3 & 55.9 & 73.1 & 64.5 & 72.5 & 68.6& 36.8\\
& Octotools & 72.8 & 48.6 & 77.9 & 71.0 & 75.1 & 69.8& \textbf{39.5}\\
& Pyvision & 72.8 & 58.1 & 74.0 &  \textbf{80.1} & 75.5 & 72.5& 35.2\\
& VTETree (Ours) & \textbf{75.9} & 59.2 & \textbf{82.7} & 76.9 & \textbf{79.2} & \textbf{75.4} & \textbf{39.5}\\
\midrule
\multirow{5}{*}{\shortstack{Qwen2.5-VL-\\7B-Instruct}} 
& COT & 67.7 & 50.3 & \textbf{73.1}  & 69.4 & 72.9 & 67.4 & 26.0\\
& VisualSketchpad & 63.3 & 33.0 & 61.5 & 44.6 & 56.5 & 52.2 & 19.1\\
& Octotools & 63.9 & 43.0 & 63.9 & 69.9 & 65.1 & 61.3& 20.4\\
& Pyvision & 53.2 & 31.8 & 55.3 & 50.5 & 52.8 & 49.2 & 19.1\\
& VTETree (Ours) & \textbf{70.3} & 50.3 & 68.3 & \textbf{71.5} & \textbf{74.3} &  \textbf{67.6} & \textbf{28.9}\\
\bottomrule

\end{tabular}
\caption{Results of Mathvista and MathVision\_MINI}
\label{table10.2}
\end{table*}

\begin{table*}[tb]

\centering
\fontsize{9pt}{10pt}\selectfont
\setlength{\tabcolsep}{1mm}
\begin{tabular}{c c |c c c c c c c}
\toprule
\multirow{2}{*}{Model} & \multirow{2}{*}{Method} &
\multicolumn{6}{c|}{\textbf{MathVista}} &
\multicolumn{1}{c}{\textbf{MathVision\_MINI }} \\
\cmidrule(lr){3-8} \cmidrule(lr){9-9}
 & & TQA & VQA & GPS & MWP & FQA & ALL & ALL \\
\midrule
\multirow{3}*{GPT-4o} 
& COT & 72.8 & 55.3 & 63.9 & 69.4 & \textbf{63.6} & 64.7 & 31.9\\
& VADAR & 37.3 & 36.3 & 35.1 & 28.0 & 20.8 & 30.5 & 12.5\\
& VTETree (Ours) & \textbf{73.4} & \textbf{59.8} & \textbf{67.8} & \textbf{71.0} & 61.7 & \textbf{66.2}& \textbf{35.2}\\
\midrule
\multirow{3}{*}{\shortstack{Qwen2.5-VL-\\72B-Instruct}}
& COT & 72.2 & 59.2 & 82.2 & 76.9 & 79.2 & 74.7& 33.6\\
& VADAR & 36.7 & 25.7 & 53.4 & 17.7 & 19.0 & 29.9 & 17.8\\
& VTETree (Ours) & \textbf{75.9} & \textbf{59.2} & \textbf{82.7} & \textbf{76.9} & \textbf{79.2} & \textbf{75.4} & \textbf{39.5}\\
\midrule
\multirow{3}{*}{\shortstack{Qwen2.5-VL-\\7B-Instruct}}
& COT & 67.7 & 50.3 & \textbf{73.1}  & 69.4 & 72.9 & 67.4 & 26.0\\
& VADAR & 17.1 & 8.9 & 9.1 & 3.2 & 5.2 & 8.2 & 3.3\\
& VTETree (Ours) & \textbf{70.3} & \textbf{50.3} & 68.3 & \textbf{71.5} & \textbf{74.3} &  \textbf{67.6} & \textbf{28.9}\\
\bottomrule

\end{tabular}
\caption{Results of Mathvista and MathVision\_MINI comparing with VADAR}
\label{table1}
\end{table*}

\subsection{C. More Experimental Results}

\subsubsection{Full main results with subset information} We first report all the subset result of the 5 benchmarks in our main experiments. The results are shown in \ref{table10.1},  \ref{table10.2}, and \ref{table10.3}

For math reasoning benchmarks, we further found that PyVision performs well only with models that excel at code generation. Since MWP questions map cleanly to programmatic arithmetic, strong models like GPT-4.1 and Qwen2.5-VL-72B-Instruct can exploit this workflow and outperform us on MWP. However, other subsets depend far less on code execution, limiting PyVision’s overall gains.

\begin{table*}[tb]
\centering
\begin{tabular}{c c |c c c c c c c c c}
\toprule

\multirow{2}{*}{Model} & \multirow{2}{*}{Method} &
\multicolumn{9}{c|}{\textbf{Blind-Subset}}\\
\cmidrule(lr){3-11}
 & & LPI & TC & SC & CL & OCC & OCP & CG & NS & ALL\\

 \midrule
\multirow{5}*{GPT-4o} & Direct & 55.0 & 58.9 & 46.7 & 69.2 & 33.8 & \textbf{32.5} & 39.8 & 87.5 & 52.9  \\
& VisualSketchpad & 41.7 & 39.3 & 46.7 & \textbf{88.4} & 28.8 & 25.0 & 30.7 & 75.0 &  47.0\\
& Octotools &36.3 & 50.0 & \textbf{54.4} & 76.0 & 28.8 & 23.8 & \textbf{44.3} & 60.0 & 46.7\\
& Pyvision & 54.3 & 71.0 & 53.3 & 62.5 & 38.8 & 22.5 & 37.5 & \textbf{95.0} & 54.4\\
& VTETree (Ours) & \textbf{56.7}  & \textbf{87.1} & 43.3 & 84.6  & \textbf{62.5} & \textbf{32.5} & 42.0 & 70.0& \textbf{59.8}\\
\midrule
\multirow{5}*{GPT-4.1} & Direct &73.0 & 66.1 & \textbf{74.4} & 79.8 & 28.8 & 27.5 & 63.6 & \textbf{95.0} & 63.5\\
& VisualSketchpad & 50.3 & 40.2 & 56.7 & \textbf{95.2} & 27.5 & 20.0 & 39.8 & 80.0 & 51.2\\
& Octotools &72.3 & 92.9 & 61.1 & 81.7 & 28.8 & 27.5 & 55.7 & 65.0 & 60.6\\
& Pyvision & 72.7 & 77.2 & 70.0 & 79.8 & 36.3 & \textbf{51.3} & \textbf{69.3} & 82.5 & 67.4 \\
& VTETree (Ours) & \textbf{73.3} & \textbf{93.8} & 62.2 & \textbf{95.2} & \textbf{66.3} & 47.5 &  55.7 &70.0 & \textbf{70.5}  \\

\midrule
\multirow{5}{*}{\shortstack{Qwen2.5-\\VL-72B-\\Instruct}} & Direct &66.0 & 75.0 & 44.4 & 83.7 & 22.5 & \textbf{37.5} & 70.5 & \textbf{100.0} & 62.4\\
& VisualSketchpad & 60.7 & 72.8 & \textbf{51.1} & \textbf{84.6} & 27.5 & 7.5 & 56.9 & 80.0 & 55.1 \\
& Octotools & 51.3 & 89.7 & 45.6 & 77.9 & \textbf{36.3} & 16.3 & 62.5 & 87.5 & 58.4\\
& Pyvision &20.0 & 71.0 & 42.2 & 64.4 & 30.0 & 16.3 & 60.2 & 65.0 & 46.1 \\
& VTETree (Ours) & \textbf{70.7} & \textbf{92.0} & 41.1 & 76.9 & 30.0 & 26.3 & \textbf{71.6} & 92.5 & \textbf{62.6}\\
\midrule
\multirow{5}{*}{\shortstack{Qwen2.5-\\VL-7B-\\Instruct}} & Direct & 45.7 & 62.9 & \textbf{62.2} & \textbf{75.0} & \textbf{27.5} & 17.5 & 65.9 & 72.5 & 53.7 \\
& VisualSketchpad & 43.0 & 37.5 & 13.3 & 65.4 & 18.8 & 12.5 & 29.5 & 45.0 & 33.1  \\
& Octotools & 49.7 & 73.7 & 14.4 & 74.0 & 27.5 & 17.5 & 51.1 & 70.0 & 47.2\\
& Pyvision & 36.0 & 55.8 & 25.6 & 18.3 & 27.5 & 16.3 & 35.2 & 27.5 & 30.3  \\
& VTETree (Ours) & \textbf{52.7} & \textbf{83.0} & 40.0 & 73.1 & 23.8 & \textbf{18.8} & \textbf{68.2} & \textbf{75.0} & \textbf{54.3} \\
\bottomrule

\end{tabular}
\caption{Results of the Blind-subset with all benchmarks.}
\label{table10.3}
\end{table*}

\subsubsection{VADAR Baseline}

First, we additionally reproduce the baseline VADAR \cite{marsili2025visual}. VADAR is a visual agent framework tailored for 3D spatial reasoning, where solving a single query requires a long sequence of perception, grounding, and inference steps. To address this, VADAR employs a collaborative agent system that incrementally constructs executable programs. It dynamically define and expand a domain-specific language (DSL) as needed, generating new functions, skills and reasoning, in two phases: the API Generation and the Program Synthesis stage.

Briefly, VADAR first uses the Signature Agent to propose candidate function names from a batch of queries, then synthesizes their implementations, and finally composes these functions into full programs.

However, we found that this paradigm is fundamentally incompatible with our benchmarks. VADAR is explicitly designed under the assumption of fully reliable tool outputs: its reasoning pipeline depends on a pre-defined global problem structure, executes programs without verification, and cannot revise, prune, or redirect its strategy based on intermediate outcomes. In other words, it assumes that tools behave like deterministic oracles and focuses on how to best coordinate perfect tools. This design philosophy is the opposite of ours. VTETree is built precisely for settings where perceptual tools are noisy, brittle, and parameter-sensitive, where the frozen VLM does not know which label set, threshold, or invocation is correct. 

Therefore, while VADAR is effective for spatial reasoning tasks with deterministic signals, it cannot adapt to the uncertain, tool-dependent mathematical reasoning and high-resolution perception required in our benchmarks. See Table~\ref{table1} for a detailed results.

\subsubsection{More Benchmarks}

\begin{table}[t]
\fontsize{9pt}{10pt}\selectfont
\setlength{\tabcolsep}{1mm}
\centering
\begin{tabular}{c c |c c}
\toprule
Model & Method &  Depth (124) & Spatial (143) \\
\midrule
\multirow{4}*{GPT-4o} & Direct & 71.8 & 81.1 \\
& VisualSketchpad & \textbf{83.9} & 81.8 \\
& Pyvision & 26.6 & 65.0 \\
& VTETree (Ours) & 72.6  & \textbf{86.0} \\
\midrule
\multirow{4}{*}{\shortstack{Qwen2.5-\\VL-72B-\\Instruct}} & Direct & 83.9 & 88.8 \\
& VisualSketchpad & 80.6 & 86.0 \\
& Pyvision & 66.1 & 82.5 \\
& VTETree (Ours) & \textbf{92.7} & \textbf{90.2} \\
\midrule
\multirow{4}{*}{\shortstack{Qwen2.5-\\VL-7B-\\Instruct}} & Direct & \textbf{70.9} & \textbf{84.6} \\
& VisualSketchpad & 53.2 & 49.0 \\
& Pyvision & 58.1 & 49.7 \\
& VTETree (Ours) & 64.5 & 75.5 \\
\bottomrule

\end{tabular}
\caption{Results of the Relative Depth and Spatial Reasoning subset of BLINK benchmark}
\label{table_blink}
\end{table}

We further evaluate our framework on selected subsets of the BLINK Benchmark, which consists of visual perception tasks that are trivial for humans but remain highly challenging for multimodal LMs. Specifically, we experiment on two subsets: Relative Depth and Spatial Reasoning. The former aligns naturally with our depth estimation tool, while the latter primarily relies on the detector and zoomer modules. Results are shown in table \ref{table_blink}

On the BLINK\_Depth subset, we observe an interesting divergence across model. For models with strong grounding capabilities, such as Qwen2.5-VL-72B-Instruct, VTETree achieves results significantly better than baseline agents. In these cases, the model correctly localizes the circled positions A and B in the image, invokes the depth estimation tool to obtain a depth map, and then uses the Python code generator to extract the corresponding pixel values for comparison. This pipeline yields accurate and robust decisions.

However, performance degrades markedly for weaker models. For GPT-4o, the limited grounding ability often leads to incorrect identification of points A and B, causing substantial drops in accuracy despite the correct use of tools. Therefore, VisualSketchpad can outperform VTETree, because it has rigid procedure of generating a depth map and overlaying it onto the image, avoiding the failure mode caused by inaccurate localization. For Qwen2.5-VL-7B-Instruct, constrained by its weak tool-cooperation capabilities, the model tends to bypass grounding altogether and directly interpret the depth map holistically, even its perception of the map is unreliable. Although VTETree still performs better than other agentic baselines, since its structured framework avoids writing complex functions and reduces the burden on the model, its performance remains inferior to directly answering the question without tool use.

This phenomenon can further be observed in the Relative Spatial subset. Similar to the VStar Spatial setting, both GPT-4o and Qwen2.5-VL-72B-Instruct exhibit consistent improvements when equipped with our VTETree framework. However, due to its limited capacity, Qwen2.5-VL-7B-Instruct does not always reliably understanding the semantics of bounding boxes. Unlike the VStar Spatial tasks where visual understanding is inherently constrained, this task does not impose such perception barriers, leading directly answering the question  can achieve better outcomes.

For qualitative analysis, we present representative examples from each subset, illustrating how VTETree handles fine-grained perceptual cues and tool interactions in these tasks. Additional explanations and extended case studies are provided in the next section in Appendix D.

\subsubsection{Same-Evidence Control}
\label{app:same-evidence}

To isolate whether the improvements of VTETree arise merely from access to additional visual evidence, we construct a same-evidence control without tree-based context. This variant uses the same verified visual evidence collected by VTETree, but flattens the evidence before final answering, removing the parent--child relations, branch states, and tree-based scheduling information. As shown in Table~\ref{tab:same_evidence_flat}, the flattened variant consistently underperforms VTETree across both VStarBench and MathVista. The gap remains under both GPT-4o and GPT-4.1, showing that the gains of VTETree cannot be attributed solely to visual-evidence acquisition. Instead, organizing evidence through explicit branches and preserving its structural context contribute to more reliable tool cooperation and final reasoning.

\begin{table}[t]
\centering
\fontsize{9pt}{10pt}\selectfont
\setlength{\tabcolsep}{1mm}
\begin{tabular}{lcccc}
\toprule
& \multicolumn{2}{c}{GPT-4o}
& \multicolumn{2}{c}{GPT-4.1} \\
\cmidrule(lr){2-3}
\cmidrule(lr){4-5}
Method & VStar & MathVista & VStar & MathVista \\
\midrule
Same evidence w/o tree
& 82.2 & 64.9 & 84.8 & 73.2 \\
VTETree
& \textbf{83.8} & \textbf{66.2}
& \textbf{86.9} & \textbf{73.8} \\
\bottomrule
\end{tabular}
\caption{Accuracy (\%) of the same-evidence control without
tree-based context.}
\label{tab:same_evidence_flat}
\end{table}

\subsubsection{Cost-Matched Text-Centric Tree Baselines}
\label{app:text-centric-tree}

We further compare VTETree with two text-centric Tree-of-Thought variants under GPT-4.1. ToT-BFS performs breadth-first textual tree search with depth $T=3$, $k=2$ branches generated from each state, and beam size $b=4$. ToT-Select retains the same depth and branching factor but selects a single frontier text node at each step using a scoring procedure analogous to the Tool Selector in VTETree. Unlike VTETree, both variants branch only over textual reasoning states and do not organize verified visual tool outputs as tree nodes.

Table~\ref{tab:text_centric_extended} reports accuracy together with token usage and wall-clock time. ToT-BFS uses comparable or greater inference cost than VTETree but provides only marginal improvements over direct prompting. ToT-Select is more economical, yet performs below both direct prompting and ToT-BFS on the two benchmarks. VTETree retains a substantial accuracy advantage despite the expanded textual-search budgets. These results indicate that deeper textual branching or frontier selection alone cannot recover from tool-induced visual errors; the key difference is VTETree's use of verified visual evidence as the state of tree-based planning.

For the visually adapted tree-search baselines under GPT-4.1, both LATS~\cite{zhou2023language} and MCTS-based ToolTree~\cite{yang2026tooltree} are equipped with the same visual tool set and image inputs as VTETree. Whereas LATS and ToolTree optimize single trajectories using scalar evaluation or MCTS feedback, VTETree combines cross-tool branching with within-tool parallel exploration and preserves multiple visual evidence paths. Under this shared-tool setup, LATS achieves $75.9\%$ on VStarBench and $65.7\%$ on MathVista (compared with $86.9\%$ and $73.8\%$ for VTETree), while ToolTree achieves $72.8\%$ on VStarBench.

\subsubsection{Verifier Comparison Across Different VLMs}
\label{app:verifier-vlms}

To test whether using the same frozen backbone as the Verifier introduces shared-model bias, we evaluate independent VLMs as the Verifier on the candidate crops collected on VStarBench with GPT-4.1 under the same $\ge 90\%$ ground-truth box coverage criterion. Under this criterion, the shared GPT-4.1 Verifier achieves a $0.93\%$ false rejection rate and a $40.88\%$ false retention rate. Replacing it with independent models changes precision and recall by $-6.69$ and $-4.95$ percentage points for GPT-6 Luna, and by $+6.28$ and $+0.62$ percentage points for GPT-6.1 Terra. These results indicate that verification quality is governed primarily by the capability of the VLM rather than whether the Verifier shares weights with the agent backbone.

\subsubsection{Multi-Run Variance Analysis} Since closed-source API backends are not strictly deterministic even with temperature $0.0$ and a fixed random seed, we evaluate the run-to-run stability of VTETree over three independent runs on VStarBench using GPT-4.1. The three runs achieve accuracies of $88.0\%$, $86.9\%$, and $87.4\%$, yielding a mean accuracy of $87.4\%$ with a sample standard deviation of $0.52$ percentage points and a $95\%$ $t$-confidence interval of $[86.1\%, 88.7\%]$. This narrow spread confirms that VTETree's performance is stable across repeated API evaluations and that its gains over baselines are not attributable to sampling noise.

\subsubsection{More Cost and Efficiency Analysis}
To verify whether our cost-efficiency findings generalize beyond VStarBench, we perform the same token-normalized self-consistency (SC) comparison on HRBench4K with GPT-4.1. Table~\ref{tab:hrbench_cost} reports per-run token usage, SC repetitions, single-run and SC accuracies, per-run latency, and total sequential wall-clock time across baselines. All baselines remain below VTETree ($77.4\%$). Notably, compared with OctoTools, VTETree consumes slightly fewer tokens per query ($37{,}351.7$ vs.\ $37{,}806.3$) with a moderate wall-clock overhead ($109.29$\,s vs.\ $70.29$\,s), while achieving a $+9.6$ percentage-point accuracy gain ($77.4\%$ vs.\ $67.8\%$). 

\begin{table}[t]
\centering
\fontsize{9pt}{10pt}\selectfont
\setlength{\tabcolsep}{1mm}
\begin{tabular}{l | c c c c}
\toprule
  & VSP & OctoTools & PyVision & VTETree \\
\midrule
Tokens / run  & 17747.1 & 37806.3 & 11805.2 & 37351.7 \\
Runs (SC) & 3 & 1 & 4 & 1 \\
SC acc.  & 74.1 & 67.8 & 76.3 & \textbf{77.4} \\
Single-run acc. & 72.9 & 67.8 & 75.3 & 77.4 \\
Time / run (s)  & 56.09 & 70.29 & 32.69 & 109.29 \\
Total time (s) & 168.27 & 70.29 & 130.74 & 109.29 \\
\bottomrule
\end{tabular}
\caption{Cost and efficiency comparison on HRBench4K with GPT-4.1.}
\label{tab:hrbench_cost}
\end{table}

\subsubsection{Tree-Width Ablation on a Smaller Backbone}
\label{app:small-model-branching}

To examine how tree branching behaves when the backbone VLM has weaker implicit planning capability, we conduct a tree-width ablation on VStarBench using Qwen2.5-VL-7B-Instruct. As summarized in Table~\ref{tab:qwen7b_branching}, increasing $B$ from $1$ to $3$ improves accuracy from $78.5\%$ to $82.7\%$ ($+4.2$ percentage points), which is notably larger than the $+2.6$ gain observed on GPT-4o ($81.2\%$ to $83.8\%$). This supports our observation that stronger backbones can partially compensate for tool unawareness through implicit planning, whereas smaller models benefit more from explicit multi-branch visual-evidence exploration.

\begin{table}[t]
\centering
\fontsize{9pt}{10pt}\selectfont
\setlength{\tabcolsep}{1.5mm}
\begin{tabular}{lcccc}
\toprule
Backbone (VStarBench) & $B{=}1$ & $B{=}2$ & $B{=}3$ & $\Delta(1{\to}3)$ \\
\midrule
GPT-4o & 81.2 & 82.7 & \textbf{83.8} & +2.6 \\
Qwen2.5-VL-7B-Instruct & 78.5 & 78.0 & \textbf{82.7} & +4.2 \\
\bottomrule
\end{tabular}
\caption{Tree-width ($B$) ablation on VStarBench ($M{=}5$, with Verifier) across backbone scales.}
\label{tab:qwen7b_branching}
\end{table}

\subsection{D. More Qualitative Examples}
\label{Examples}

\begin{figure*}[t]
  \centering
  \begin{subfigure}[t]{0.85\textwidth}
    \centering
    \includegraphics[width=\textwidth]{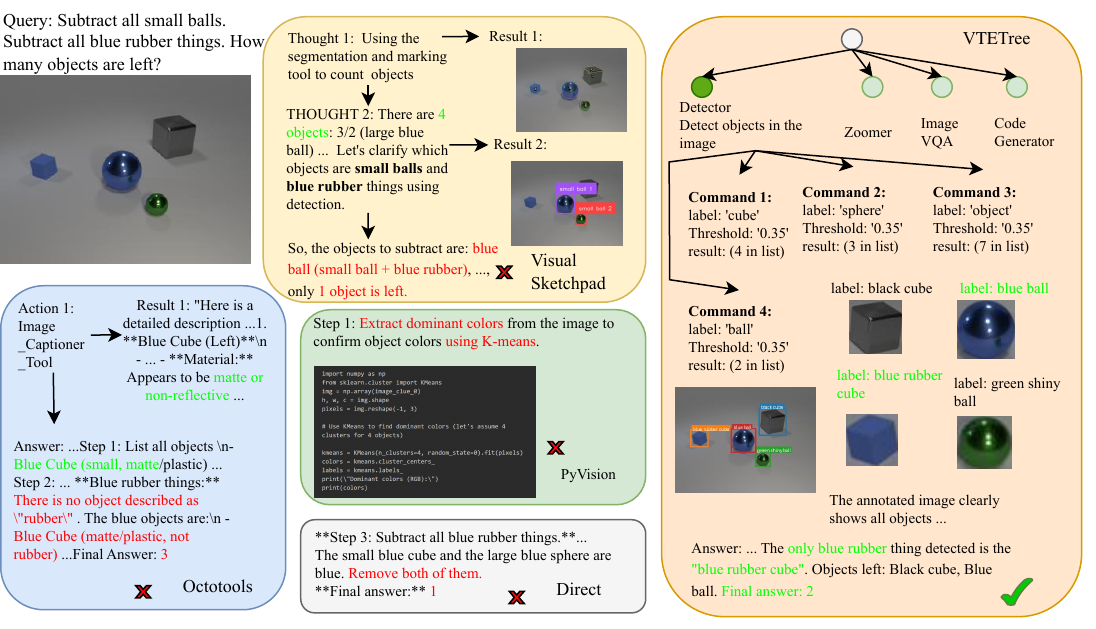}
    \label{fig:case-3}
  \end{subfigure}
  \hfill

   \begin{subfigure}[t]{0.85\textwidth}
    \centering
    \includegraphics[width=\textwidth]{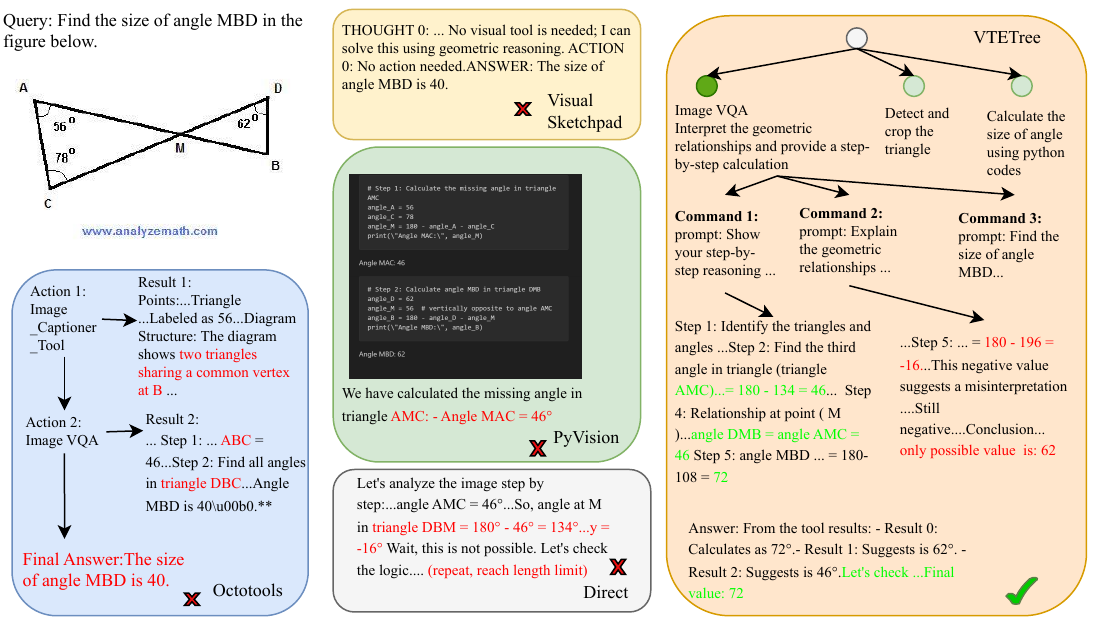}
    \label{fig:case-4}
  \end{subfigure}
  \hfill

  \caption{More Qualitative case studies on Math reasoning benchmarks}
  \label{fig:more-qualitative-math}
\end{figure*}

We present examples on math reasoning benchmarks in Figure~\ref{fig:more-qualitative-math}, illustrating how the tree-based planner and parallel executor jointly enhance reasoning performance and tool cooperation. The two cases are originated from MathVista with GPT-4.1.

The first case in figure~\ref{fig:more-qualitative-math} demonstrates VTETree’s ability to handle more complex visual reasoning tasks. By enlarging the detection scope, it identifies all relevant objects that must be counted and assigns the correct category labels for subsequent reasoning, leading to higher accuracy in multi-object scenarios.

The second case in figure~\ref{fig:more-qualitative-math} shows that the benefits of VTETree extend beyond detection-based tools. Even in geometric tasks that rely on reasoning-oriented tools or direct VLM calls, VTETree improves performance by generating multiple alternative reasoning paths, analogous to self-consistency in VLMs. This illustrates that our design provides a generalizable enhancement across diverse tool modalities.

\begin{figure*}[t]
  \centering
  \begin{subfigure}[t]{0.99\textwidth}
    \centering
    \includegraphics[width=\textwidth]{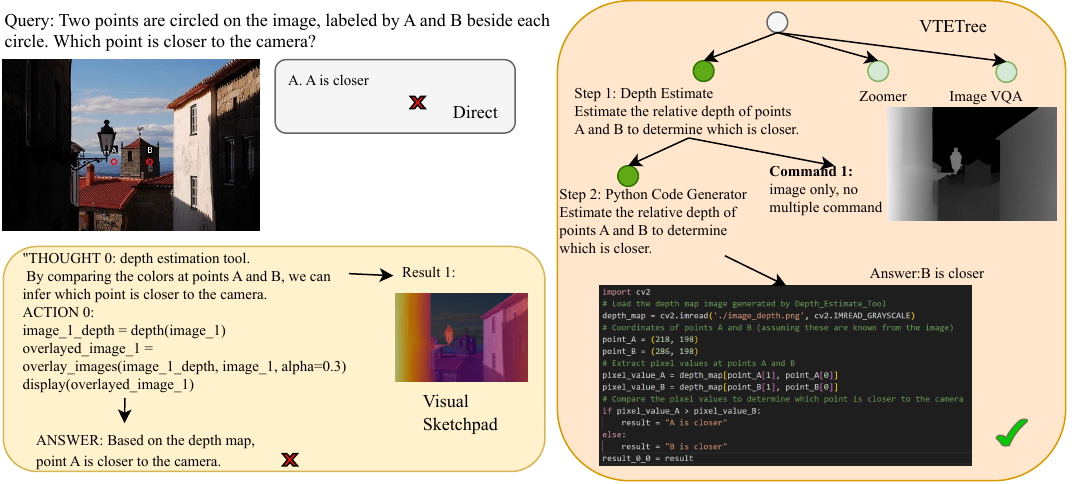}
    \label{fig:case-5}
  \end{subfigure}
  \hfill

   \begin{subfigure}[t]{0.99\textwidth}
    \centering
    \includegraphics[width=\textwidth]{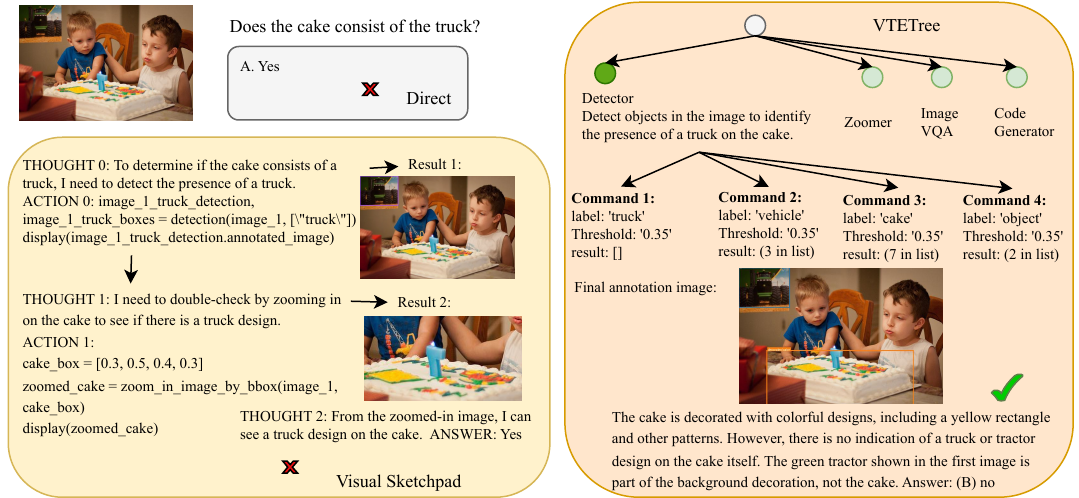}
    \label{fig:case-6}
  \end{subfigure}
  \hfill

  \caption{More Qualitative case studies on BLINK Depth and Spatial benchmarks}
  \label{fig:more-qualitative-cases-1}
\end{figure*}

We further present examples in Figure~\ref{fig:more-qualitative-cases-1}, illustrating how the tree-based planner and parallel executor jointly enhance reasoning performance and tool cooperation. The first case is drawn from Blink\_Depth with Qwen2.5-VL-72B-Instruct, while the second case is drawn from Blink\_Spatial with GPT-4o.

In this example from Blink\_Depth, we observe that when the model possesses sufficient grounding ability, it can effectively coordinate multiple tools to complete the task. As shown in the example, the model first invokes the depth estimation tool to obtain a depth map. After inspecting the result, it recognizes the need to extract pixel values at specific locations and accurately identifies the corresponding coordinates. It then generates appropriate Python code to retrieve the depth values, demonstrating a coherent tool-use pipeline that integrates perception, localization, and executable code generation.

In this example from Blink\_Spatial, the benefits of parallel execution become even more evident. Our architecture can generate multiple commands that retrieve entirely different but task-relevant objects, and then reason over the final annotated image to infer relational properties such as spatial relation. This contrasts with prior systems like Visual Sketchpad, where the model mistakenly interpreted the pattern on a person’s clothing as the truck on the cake, leading to an incorrect conclusion. 

Therefore, we further demonstrate that our model can enable more tool cooperation in different step, while the parallel execution strategy can further avoid confusions and yields more reliable spatial understanding.

\begin{table}[t]
\centering
\begin{tabular}{lc}
\toprule
Configuration & Final Value \\
\midrule
Maximum tree width $B$ & 3 \\
Parallel commands $M$ & 5 \\
Maximum inference steps $L$ & 10 \\ 
Maximum output tokens per step &  4000\\ 
Temperature &  0.0\\ 
Top-$p$ &  0.99\\ 
Random seed &  42\\ 
Execution timeout &  300\\ 
\bottomrule
\end{tabular}
\caption{Final architecture-level and inference configurations
of VTETree.}
\label{tab:vtetree-config}
\end{table}

\begin{table}[t]
\centering
\begin{tabular}{ll}
\toprule
Tool & Final Configuration \\
\midrule
Object Detector & groundingdino\_swint\_ogc.pth  \\
Segmentation & facebook/sam2.1-hiera-base-plus  \\
Depth Estimator & LiheYoung/depth\_anything\_vitl14  \\
Zoomer &  backbone VLM \\
Image VQA & backbone VLM \\
Python Code Generator & backbone VLM \\
\bottomrule
\end{tabular}
\caption{Final tool configurations.}
\label{tab:tool-configurations}
\end{table}

\subsection{E. Virtual Tool List}
In section 4.3, to test the scalability of VTETree under larger tool space, we further include 15 \emph{virtual visual tools} from ToolBench\cite{qin2023toolllm} which returns empty results but practically expand the action space, covering common but out-of-domain functions such as image editing.  Full virtual tool list is shown in figure \ref{list1},\ref{list2},\ref{list3},\ref{list4}.

\subsection{F. Reproducibility Details and Evaluation Protocols}
\label{app:reproducibility}

\subsubsection{Hyperparameter Settings and Ablation Protocol}

All architecture-level and inference hyperparameters of VTETree, including the maximum tree width ($B=3$) and the number of parallel commands ($M=5$), are fixed prior to the main experiments. We further conduct the component ablations over $B\in\{1,2,3,4\}$ and $M\in\{1,3,5\}$ on VStarBench and MathVista. Consistent with this choice, $B=3$ achieves the highest accuracy on MathVista and ties the best result on VStarBench without the extra tree width of $B=4$, and $M=5$ attains the highest accuracy on both benchmarks within the evaluated range. 

\subsubsection{Final Experimental Configurations}
\label{app:final-configurations}

Tables~\ref{tab:vtetree-config} and~\ref{tab:tool-configurations} summarize the final configurations used in all experiments. Unless otherwise specified, the same configuration is used across all benchmarks. The complete configuration files are also included in the supplementary code archive.

For VisualSketchpad, OctoTools, PyVision, and VADAR, we follow their official implementations and default configurations, except for sharing the visual tools explicitly described in the main paper. The configurations of the text-centric baselines are reported together with their results in Appendix C.

\subsubsection{Randomness and Number of Runs}
\label{app:randomness-runs}

For all supported API calls, we set the explicit random seed to 42 and use temperature 0.0. Nevertheless, exact determinism cannot be guaranteed because of randomness in the API backend. Unless otherwise stated, each reported result is obtained from one complete evaluation run over the corresponding benchmark. 

\subsubsection{Computing Infrastructure}
\label{app:computing-infrastructure}

Closed-source backbone models are accessed through their corresponding APIs, while open-source backbone models and specialist visual tools are executed on the local computing infrastructure summarized in Table~\ref{tab:computing-infrastructure}. The same software environment is used across all locally executed experiments.

\begin{table}[t]
\centering
\begin{tabular}{@{}lp{0.56\columnwidth}@{}}
\toprule
Component & Specification \\
\midrule
GPU model &  A6000\\
Number of GPUs &  8\\
GPU memory &  48 GB per GPU \\
CPU model &  Intel(R) Xeon(R) Platinum 8358P CPU @ 2.60GHz\\
System memory &  503Gi \\
Operating system & Ubuntu 24.04.4 LTS \\
\midrule
Python &  3.10.16 \\
CUDA &   12.4 \\
PyTorch &  2.6.0 \\
Transformers &  4.57.1\\
vLLM &  0.8.4 \\
OpenAI Python package &  1.75.0\\
\bottomrule
\end{tabular}
\caption{Hardware and software infrastructure used in the
experiments.}
\label{tab:computing-infrastructure}
\end{table}

\subsubsection{Evaluation Metrics}
We use accuracy as the primary metric, following the standard evaluation protocols of the evaluated benchmarks. We additionally report token usage and wall-clock time to measure inference cost. Accuracy evaluates task performance, while token usage and wall-clock time characterize computational efficiency.

\subsubsection{Code Availability}
The supplementary code archive contains the VTETree implementation, benchmark runners, and evaluation scripts used in this work. The code will be publicly released upon publication under a license that permits free use for research purposes.

\begin{figure*}[t]
\begin{tcolorbox}[colback=gray!10,colframe=black]
Solve the following problem step by step. First, write 2–4 high-quality plans that obey every rule listed below.

Question: \{question\}
Image: \{image\_infos\}

Available tools: \{available\_tools\}

Metadata for the tools: \{filtered\_toolbox\_metadata\}

Specific instructions for tools:

\{plan\_instructions\}

For each step in your plan, it should start with Step x: \textlangle sub\_goal\textrangle , together with the Action: \textlangle Tool\_Name\textrangle  drawn from Available tools.

You need 2–4 distinct, high-quality plans. We will merge your plans into a single image‑centric execution tree rooted at the original image.

Duplicate-step prohibition across plans: once a particular (Action, Input image) pair is used in Step 1 of any plan, it may not reappear as Step 1 in any subsequent plan. Different initial tools or different input nodes are required for the remaining plans. If you don't have any tool to call, you can stop generate new plan.

If you need a specific tool, describe its one-line call in that step. For general image processing (annotation, cropping, blending, etc.), choose Python\_Code\_Generator\_Tool and describe the intended code.

Why generate different plans:

Each step’s action creates or selects a concrete image artifact (e.g., original image, zoom crop, detection crop, depth map), and each node in the tree corresponds to such an image. Different plans provide alternative first‑step actions and complementary branches; during execution, branches may share nodes and exchange results. The executor will traverse this tree, reuse helpful nodes across paths, and combine branches to reach a final answer.

Format restrictions (strict):

- Prefix each path with `\#\#\# PLAN n:` (n starts from 1).

- Separate steps with a line containing exactly `----`.

- Separate paths with a line containing exactly `====`.

- Each step must include exactly these three lines, other lines including the command/parameters/call of tools are strictly forbidden:

  Step k: \textlangle sub\_goal description\textrangle 
  
  [Input image: \textlangle only use canonical node identifiers: `original images` for the all input images, or `generated images from Plan x Step y` for derived artifacts. If a node internally contains multiple pictures, still reference it by its single identifier; never invent names such as `image 2`, `candidate 3`, etc.'\textrangle ]
  
  Action: \textlangle Tool\_Name\textrangle 
\end{tcolorbox}
\caption{Prompt used for the Plan Generator.}
\label{plangenerator}
\end{figure*}

\begin{figure*}[t]
\begin{tcolorbox}[colback=gray!10,colframe=black]
Question: {question}

Metadata for the tools: \{filtered\_toolbox\_metadata\}

Specific instructions for tools:
\{plan\_instructions\}

candidate steps: \{candidate\_steps\}

Please sort the candidate steps by their relevance to the question and their probability to solve the problem.

For questions relevant to object attribution or counting, prefer steps involving object detection.

For questions relevant to reasoning or general visual questions such as art styles, prefer steps involving generalist solution generator.

Answer format: 

Results: [...] (example,plan index only (1,2,3,...) in list)
\end{tcolorbox}
\caption{Prompt used for the Tool Selector.}
\label{planselect}
\end{figure*}

\begin{figure*}[t]
\begin{tcolorbox}[colback=gray!10,colframe=black]
For the given step, please determine the some possible execution commands.
Context:
Query: \{question\}

Image: \{image\_infos\}

Sub\_goal: \{sub\_goal\}

Tool name: \{tool\_name\}

\{f'Metadata for this tool: {filtered\_toolbox\_metadata}' if tool\_name!='Python\_Code\_Generator\_Tool' else 'Remember, the code generated wiil be directly executed, so do not write any Example value, use the value directly for the images.'\}

\{input\_param\_instruction if input\_param\_instruction is not None else ''\}

Please generate the command for specific command by considering the sub\_goal and tool\_name for the current step.

Remember, all the tool can be used more than once in one step. You may use any valid Python code in combination with the tool execution command. This includes external libraries (e.g., Pillow, OpenCV) as well as standard Python constructs (e.g., if statements, for loops, built-in functions).

\{diversity\_prompt\}

All the python codes should be wrapped by ``` as a target. All the command to call the specific tool should in the format of 'execution = ...' and follow the demo\_commands in the metadata.

Please end the generated python code as 'execution = ...', and put all the return information into the execution variable in dict, string or list of dicts format (list of list is not acceptable). The image has been input into the python context in the below input codes, so you don't need to write it again. If you want to return images, please first save it under the path {root\_cache\_dir} and return it in list format. The list is in the format of [{{'saved\_image\_path':...}},...] for all images.

Response Format:
...
\end{tcolorbox}
\caption{Prompt used for the Multiple Command Generator.}
\label{commandgenerator}
\end{figure*}

\begin{figure*}[t]
\begin{tcolorbox}[colback=gray!10,colframe=black]
Task: You are evaluating whether each provided result (usually an image or text) keeps useful evidence for solving the question.

Context:

Question: \{question\}

\{all\_result\}

Evaluation guide:

1.  **(Partial Match is Helpful):** If the question mentions multiple objects (e.g., "apple and orange") and the result contains **only one** of them (e.g., "orange"), you **must** classify it as `helpful`.

2.  **(Any Match is Helpful):** If the result preserves **any** object or information referenced in the question, it is `helpful`, even if it doesn't answer the whole question by itself. 

3.  **(Rule of the total):** If the question mention about **total objects** or **left objects**, then any object detected should all be seen as helpful, since we need to calculate the total number. 

4.  **(Irrelevance is Unhelpful):** A result is `unhelpful` **only if** it is **completely irrelevant** (i.e., it contains *none* of the objects or information the question is asking for).

Response Format:

\#\#\# Analysis:

1.  **Question Targets:** \textlangle Identify all key objects/concepts the Question is asking for.\textrangle

2.  **Result Content:** \textlangle Factually describe what is in the provided Result.\textrangle

3.  **Rule Application:** \textlangle Compare Targets and Content. Explicitly state which rule from the guide applies. E.g., "Rule 1 applies because the Result contains [Object X], which is one of the [Object X, Object Y] targets in the Question."\textrangle

\#\#\# Conclusion: helpful/unhelpful
\end{tcolorbox}
\caption{Prompt used for the Verifier.}
\label{verify}
\end{figure*}

\begin{figure*}[t]
\begin{tcolorbox}[colback=gray!10,colframe=black]
Task:

You are given several results generated by tools.

Your task is to carefully analyze and group them **based on visual similarity**.

\#\#\# Important instructions:

1. **Do not put all images into one group by default.**
   Each group must contain only images that **look visually identical or almost identical**.
   
2. If some images are **clearly different** in color, object type, layout, or annotation style, they **must be separated** into different groups.

3. You can create any number of groups as needed. Each index must belong to **exactly one** group.

4. Give each group a **short and descriptive label** that captures their shared visual property and relevant to the context or question. It should less than three words.

Examples: `"purple blocks"`, `"annotated image"`. If you want to number the objects, you can use `"object 1"`, `"object 2"`, etc. Do not add any position word into the label, such as "left box" is not allowed.
   
5. You must answer the group information start with must begin with '\#\#\# Conclusion:'. Then Each group must appear on its own line with the index list, such as "Group 1: [1,3], label 1: 'trash can'".

Context:

Question: {question}

Response Format:

\#\#\# Conclusion:

Group 1: [], label 1: '...'

Group 2: [], label 2: '...'

...
"""
\end{tcolorbox}
\caption{Prompt used for grouping in the Verifier.}
\label{grouping}
\end{figure*}

\begin{figure*}[t]
\begin{tcolorbox}[colback=gray!10,colframe=black]
You are coordinating a multi-step tool-augmented reasoning pipeline for the following query:

Question: \{question\}

Current sub-goal: \{sub\_goal\}

Tool just executed: \{tool\_name\}

All Results available: \{os.linesep.join(Memory\_Tree)\}

Evaluate the current progress and decide the next action. Avoid premature answers. Prefer continuing with verifiable, tool-based analysis unless the evidence is quantitatively sufficient and unambiguous.

Decision instructions:

1. If the current evidence is enough to answer the question with high confidence, choose "answer".

2. If more processing is needed (e.g., run Python code on depth map, inspect another area), choose "continue".

3. When answering, provide a concise final answer consistent with the original choices or free-form response as required by the task.

4. Absence of target objects or incomplete evidence should be treated as "insufficient information". In such cases, choose "continue".

5. For tasks involving choose which pixel value is higher, you must choose "continue" for code-level analysis.

Response JSON format (single line):

\{\{
    "decision": "answer or continue",
    "analysis": "...",
\}\}
\end{tcolorbox}
\caption{Prompt used for the Terminate Decider.}
\label{terminate}
\end{figure*}

\begin{figure*}[t]
\begin{tcolorbox}[colback=gray!10,colframe=black]
{\centering
Object Detector\par}

\textbf{Plan Level:}

tool\_description= "A tool that detects objects in an image using the Grounding DINO model and saves individual object images. "

plan\_instruction= "If the object is detected, you don't need to call other tool to zoom in it. The zoomed image of the detected object is provided in the saved image paths in the output."

\textbf{Execute Level:}

input\_types=\{
    "image": "str - The path to the image file.", 
    "labels": "list - A list of object labels to detect.",
    "threshold": "float - The confidence threshold for detection (default: 0.35).",
\}

output\_type = 'list - A list of detected objects with their confidence scores, bounding boxes in the original image, and zoomed saved\_image\_paths for the detected objects.'

demo\_commands=[
    ‘execution = object\_detector.execute(image=\\"path/to/image.png", labels=["baseball", "basket"])‘,
    ‘execution = object\_detector.execute(image="path/to/image.png", labels=["car"], threshold=0.35)‘
]

param\_instruction = "The input threshold is given with a default value of 0.35, which is suitable for most cases. Higher value may unacceptable since it will mask almost all probable objects."

diverse\_instruction = "You must ensure that each of the  command selects a different target to detect."

{\centering
Segmentation\par}

\textbf{Plan Level:}

tool\_description="A tool that performs image segmentation using the Segment Anything V2 model, supporting automatic generation, box-based, and point-based modes, and outputs the path to the segmented overlay image."

\textbf{Execute Level:}

input\_types=\{
    "image": "str - The path to the image file.",
    "input\_box": "list - A list for specifying specific objects with boxes. Boxes are provided in the list of [x1,y1,x2,y2] format.",
    "input\_point": "list - A list for specifying specific objects with points. Points are input to the model in the list of (x,y) format",
    "input\_label": "list - A list together with input\_point. Each label in the list infer a point with labels 1 (foreground point) or 0 (background point) in order.",
    "label": "str - The label for whether use point segment ('label'), box segment ('label') or automatic mask generator ('all')",
\}

output\_type="dict - A single value dictionary for image path as {'saved\_image\_path': ...}. The output path of the image with generated masks on it."

demo\_commands=[
'execution = segmentation.execute (image="path/to/image.png", labels="all")', 
'execution = segmentation.execute (image="path/to/image.png", labels="label", input\_box=[[0,100,100,200], [100,200,200,300]])', 
'execution = segmentation.execute (image="path/to/image.png", labels="label", input\_point=[(100,200), (200,300)],input\_label=[0,1])'
]

diverse\_instruction = "You must ensure that each of the  command selects a different box, point or different mode."

\end{tcolorbox}
\caption{Prompt in the tool card for part of the Specialist visual  tools.}
\label{special1}
\end{figure*}

\begin{figure*}[t]
\begin{tcolorbox}[colback=gray!10,colframe=black]

{\centering
Depth Estimate\par}

\textbf{Plan Level:}

tool\_description="A tool that estimate the relative depth in an image using the Depth Anything model. "

plan\_instruction= "The generated depth image is pure for depth and may mask the original visual details for target objects in the image. This tool can only generate a coarse depth map within a single image, so you can compare which region is closer or farther from the camera. It cannot compare depth between different images, and cannot use to determine the spatial relationship."

\textbf{Execute Level:}

input\_types=\{
    "image": "str - The path to the image file.",
\}

output\_type="dict - A single value dictionary for image path as {'saved\_image\_path': ...}. The path to the output image file with pixel-level depth information. The lighter color (larger pixel value) in the circle means the point is closer to the camera."

demo\_commands=[
execution = depth\_estimate.execute(image=\\"path/to/image.png")
]

diverse\_instruction = None (no selectable parameters)

\end{tcolorbox}
\caption{Prompt in the tool card for part of the Specialist visual  tools.}
\label{special2}
\end{figure*}

\begin{figure*}[t]
\begin{tcolorbox}[colback=gray!10,colframe=black]

{\centering
Python Code Generator\par}

\textbf{Plan Level:}

tool\_description="A tool that generates and executes Python code snippets for basic arithmetical calculations and math-related problems. It can also use Opencv and Pillow packages for specific visual processing, including cropping, rotating and transforming."

\textbf{Execute Level:}

No specific prompt. See multiple command generator in figure \ref{commandgenerator} for specific lines.

\vspace{1em}

{\centering
Zoomer\par}

\textbf{Plan Level:}

tool\_description="A tool that can crop and zoom in an image."

plan\_instruction = "You can directly call this tool in the region you preferred for more exploration instead based on boxes generated from other tool. You can use your internal knowledge to decide the bounding box for zooming."

\textbf{Execute Level:}

input\_types=\{
    "box": "list of float - The coordinate in the bounding box of the position to zoom in. It should be in the format of [x1, y1, x2, y2] where (x1, y1) is the top-left corner and (x2, y2) is the bottom-right corner of the bounding box. The coordinates should be the absolute value relative to the image size.",
    "image": "str - The path to the image file.",
    "original\_size": "list of int - The original (width, height) of the provided image."
\}

output\_type="dict - A single value dictionary for image path as {'box': [...], 'saved\_image\_path': ...}.The save path of the zoomed in image with the original bounding box."

demo\_commands=[
execution = zoom\_in\_image.execute(box=[100, 200, 500, 600],image="path/to/image.png",original\_size=[1000,800]
]

diverse\_instruction = 'In this tool, you should create different crops focus on totally different areas (IoU $<$ 0.1). If the sub\_goal references multiple targets, each should get its own crop in different command.'

\end{tcolorbox}
\caption{Prompt in the tool card for part of the  VLM-Based visual  tools.}
\label{llmastool1}
\end{figure*}

\begin{figure*}[t]
\begin{tcolorbox}[colback=gray!10,colframe=black]

{\centering
Image VQA\par}

\textbf{Plan Level:}

tool\_description="A generalized tool that takes query from the user as prompt, and answers the query in the prompt. It can accept an image. "

plan\_instruction="Call this tool to interpret or compare the visual artifacts already generated. It can only generate text, and cannot generate images for further analysis."

\textbf{Execute Level:}

input\_types=\{
    "prompt": "str - The prompt that includes query from the user to guide the agent to generate response (Examples: 'Describe this image in detail').",
    "images": "list of str - The path to the image files in list (default: None).",
\}

output\_type="str - The generated response to the original query prompt"

demo\_commands=[
'execution = vqa.execute(prompt="Please answer the question: xxxxx.")', 
'execution = vqa.execute(prompt="Explain the scene in two different images.", images=["path/to/image1.png","path/to/image2.png"])',
'execution = vqa.execute(prompt="Is the number of tiny objects that are behind the small metal jet less than the number of tiny things left of the tiny sedan?", images=["path/to/image2.png"])'
]

param\_instruction = "If you want to analyze images, you need to provide the image paths in a list format. The images provided to you will not be automatically provide to the tool unless you specify in the images. Remember, the question provided to you will not be automatically provide to the tool, so you must handwrite it in the prompt for sufficient information."

diverse\_instruction = 'In this tool, you should try to generate the answer use different prompts.'

\end{tcolorbox}
\caption{Prompt in the tool card for part of the  VLM-Based visual  tools.}
\label{llmastool2}
\end{figure*}

\begin{figure*}[t]
\begin{tcolorbox}[colback=gray!10,colframe=black]

{\centering
Virtual Tool list 1\par}
\begin{lstlisting}[
basicstyle=\ttfamily\small,
columns=fullflexible,
keepspaces=true,
breaklines=true,
breakatwhitespace=false,
showstringspaces=false
]
{
    "category_name": "Visual_Recognition",
    "tool_name": "Background Remover",
    "api_name": "getImage",
    "api_description": "Retuns the result of an image that was previously handled by autoremove route for the given image Id.\naccepts two parameters:\n  - imageId: The Id of the image to get.\n  - recompute: bollean, if set to true, asks the server to remove the backgorund again for the specified ID (costs credits).\n",
    "required_parameters": [
       ...
    ],
    "optional_parameters": [
        ...
    ],
    "method": "GET"
},
{
    "category_name": "Visual_Recognition",
    "tool_name": "Background Remover",
    "api_name": "getAccount",
    "api_description": "Returns a description of your user account information.\nUseful to get the remaining credits on your account\n",
    "required_parameters": [],
    "optional_parameters": [],
    "method": "GET",
    "template_response": {
        "state": "str",
        ...
    }
},
{
    "category_name": "Visual_Recognition",
    "tool_name": "Fashion",
    "api_name": "Get version",
    "api_description": "Returns an actual version of the service in format `vX.Y.Z` where X is the version of API.",
    "required_parameters": [],
    "optional_parameters": [],
    "method": "GET"
},
{
    "category_name": "Visual_Recognition",
    "tool_name": "Image Text Recognition",
    "api_name": "Supported Languages",
    "api_description": "3 letters language codes",
    "required_parameters": [],
    "optional_parameters": [],
    "method": "GET",
    "template_response": "{\"afr\": \"str\", \"amh\": \"str\", ...}
}
\end{lstlisting}
\end{tcolorbox}
\caption{Virtual  tools list 1}
\label{list1}
\end{figure*}

\begin{figure*}[t]
\begin{tcolorbox}[colback=gray!10,colframe=black]
{\centering
Virtual Tool list 2\par}
\begin{lstlisting}[
basicstyle=\ttfamily\small,
columns=fullflexible,
keepspaces=true,
breaklines=true,
breakatwhitespace=false,
showstringspaces=false
]
{
    "category_name": "Visual_Recognition",
    "tool_name": "Fast Hcaptcha Solver",
    "api_name": "Get Response",
    "api_description": "Get response using the Id received from the create Hcaptcha Request",
    "required_parameters": [
        ...
    ],
    "optional_parameters": [],
    "method": "GET"
},
{
    "category_name": "Visual_Recognition",
    "tool_name": "Everypixel Image Recognition",
    "api_name": "/quality",
    "api_description": "This method allows you to get the quality score for your photo. ...",
    "required_parameters": [],
    "optional_parameters": [
        ...
    ],
    "method": "GET",
    "template_response": {
       ...
    }
},
{
    "category_name": "Visual_Recognition",
    "tool_name": "Everypixel Image Recognition",
    "api_name": "/quality_ugc",
    "api_description": "The main difference between Stock photo scoring and this model is in the training dataset. User-Generated Photo Scoring is a model trained on a 347 000 of user photos from Instagram. ...",
    "required_parameters": [],
    "optional_parameters": [
        ...
    ],
    "method": "GET",
    "template_response": {
        ...
    }
},
{
    "category_name": "Visual_Recognition",
    "tool_name": "Web Detection",
    "api_name": "GET Web Detection",
    "api_description": "the **important** thing is that you should use **image** as a query name\nExample (url?**image**=\u201cimage_url\u201d)",
    "required_parameters": [
        ...
    ],
    "optional_parameters": [],
    "method": "GET",
    "template_response": {
        ...
    }
}
\end{lstlisting}
\end{tcolorbox}
\caption{Virtual  tools list 2}
\label{list2}
\end{figure*}

\begin{figure*}[t]
\begin{tcolorbox}[colback=gray!10,colframe=black]
{\centering
Virtual Tool list 3\par}
\begin{lstlisting}[
basicstyle=\ttfamily\small,
columns=fullflexible,
keepspaces=true,
breaklines=true,
breakatwhitespace=false,
showstringspaces=false
]
{
    "category_name": "Visual_Recognition",
    "tool_name": "Microsoft Computer Vision",
    "api_name": "List Models",
    "api_description": "This operation returns the list of domain-specific models that are supported by the Computer Vision API. Currently, the API supports following domain-specific models: celebrity recognizer, landmark recognizer.",
    "required_parameters": [],
    "optional_parameters": [],
    "method": "GET",
    "template_response": {
        ...
},
{
    "category_name": "Visual_Recognition",
    "tool_name": "Face Detection_v3",
    "api_name": "Get version",
    "api_description": "Returns an actual version of the service in format `vX.Y.Z` where X is the version of API.",
    "required_parameters": [],
    "optional_parameters": [],
    "method": "GET"
},
{
    "category_name": "Visual_Recognition",
    "tool_name": "Wine Recognition",
    "api_name": "Get version",
    "api_description": "Returns an actual version of the service in format `vX.Y.Z` where X is the version of API.",
    "required_parameters": [],
    "optional_parameters": [],
    "method": "GET"
},
{
    "category_name": "Visual_Recognition",
    "tool_name": "Document Image Validation",
    "api_name": "GET Call",
    "api_description": "Used to fetch api result using the request id received in responses.",
    "required_parameters": [
        ...
    ],
    "optional_parameters": [],
    "method": "GET",
    "template_response": {
        "message": "str"
    }
},
{
    "category_name": "Video_Images",
    "tool_name": "Image",
    "api_name": "rainbow_manip_rainbow__get",
    "api_description": " ",
    "required_parameters": [
       ...
    ],
    "optional_parameters": [],
    "method": "GET",
    "template_response": {
        "message": "str",
        "link": "str"
    }
},
\end{lstlisting}
\end{tcolorbox}
\caption{Virtual  tools list 3}
\label{list3}
\end{figure*}

\begin{figure*}[t]
\begin{tcolorbox}[colback=gray!10,colframe=black]
{\centering
Virtual Tool list 4\par}
\begin{lstlisting}[
basicstyle=\ttfamily\small,
columns=fullflexible,
keepspaces=true,
breaklines=true,
breakatwhitespace=false,
showstringspaces=false
]
{
    "category_name": "Video_Images",
    "tool_name": "Image",
    "api_name": "wasted_image_wasted__get",
    "api_description": " ",
    "required_parameters": [
        ...
    ],
    "optional_parameters": [],
    "method": "GET",
    "template_response": {
        "message": "str",
        "link": "str"
    }
},
{
    "category_name": "Video_Images",
    "tool_name": "Image",
    "api_name": "fedora_image_fedora__get",
    "api_description": " ",
    "required_parameters": [
        {
            "name": "url",
            "type": "STRING",
            "description": "",
            "default": ""
        }
    ],
    "optional_parameters": [],
    "method": "GET",
    "template_response": {
        "message": "str",
        "link": "str"
    }
},
\end{lstlisting}
\end{tcolorbox}
\caption{Virtual tool list 4}
\label{list4}
\end{figure*}


\end{document}